\documentclass{article} %
\usepackage{iclr2027_conference,times}

\usepackage{amsmath,amsfonts,bm}

\def\eqref#1{equation~\ref{#1}}
\def\1{\bm{1}}

\DeclareMathAlphabet{\mathsfit}{\encodingdefault}{\sfdefault}{m}{sl}
\SetMathAlphabet{\mathsfit}{bold}{\encodingdefault}{\sfdefault}{bx}{n}

\iclrfinalcopy
\newcommand{\pwm}{SCWM}

\newcommand{\dswm}{DSWM}
\newcommand{\dswms}{DSWMs}
\newcommand{\vwm}{VWM}

\newcommand{\rlsynth}{RoLeSynth}

\definecolor{cvprblue}{rgb}{0.21,0.49,0.74}
\definecolor{iccvblue}{rgb}{0.21,0.49,0.74}
\usepackage[pagebackref,breaklinks,colorlinks,allcolors=cvprblue]{hyperref} 
\usepackage{url}
\usepackage{cleveref} %
\usepackage{booktabs}
\usepackage{multirow}

\newcommand{\hcref}[1]{\hyperref[#1]{\cref{#1}}}
\newcommand{\hCref}[1]{\hyperref[#1]{\Cref{#1}}}

\usepackage{tikz}
\usetikzlibrary{positioning,arrows.meta,calc,shapes.geometric,fit,backgrounds,shadows,
                decorations.pathreplacing,patterns}
\usepackage{pgfplots}
\pgfplotsset{compat=1.18}
\definecolor{ink}{HTML}{1F2430}
\definecolor{muted}{HTML}{6B7280}
\definecolor{line}{HTML}{C3C8D1}
\definecolor{frz}{HTML}{5F6773}   \definecolor{frzfl}{HTML}{F0F1F4}  %
\definecolor{trn}{HTML}{15887B}   \definecolor{trnfl}{HTML}{E4F3F0}
\definecolor{act}{HTML}{3F72A4}   \definecolor{actfl}{HTML}{EAF1F8}  %
\definecolor{vid}{HTML}{C2661A}   \definecolor{vidfl}{HTML}{FBEEE2}  %
\definecolor{stt}{HTML}{7D4CA8}   \definecolor{sttfl}{HTML}{F1EAFA}

\newcommand{\papertitle}{Beyond Pixels: Grounding Video World Models with State-Centric Information}
\title{\papertitle}

\author{\hspace*{-\tabcolsep}\makebox[\textwidth][c]{%
\begin{tabular}{c}
Alyx Liao\textsuperscript{} \qquad V\'aclav Volhejn\textsuperscript{}\thanks{Now at AMI Labs.}\qquad Am\'{e}lie Royer\textsuperscript{} \\[2pt]
{\normalfont \textsuperscript{}Kyutai, Paris } \\
\end{tabular}}}

\begin{document}

\maketitle
\lhead{}
\renewcommand{\headrulewidth}{0pt}
\thispagestyle{fancy}

\begin{abstract}
Video world models are trained to predict  future video frames from a stream of input actions, with the hope of unlocking fast, interactive and physics-accurate simulation environments from video data only.
Many state-of-the-art world models rely on off-the-shelf VAE encoders of text-to-video generative models, thus inheriting from their ad-hoc  latent space, which is also hard to interpret or control, and is not built with the task of world modeling in mind.
In contrast, in settings where hard-coded physics simulations are standard (e.g., autonomous driving or robotics), world models often rely on explicit 3D, sensor information or dedicated logic engines.
In this work, we study how explicit state information can be used alongside video data to unlock new properties of video world models: 
We first show that a modular training recipe enables improved efficiency.  
We also exploit the structure of the state space to infuse LLM priors during training as a form of data augmentation to correct policy bias or introduce novel actions. 
Second, we propose a dual-stream model where states and frames are noised separately, such that the model can also train on unpaired data: With only 10\% of the clips paired and the rest video-only, it comes within 0.4 gFID of the fully paired model with the same state error.  We show that modeling both the states and video streams jointly also induces a natural measure of uncertainty of the full world state, which may only be partially observable in the video.
Finally, we design state-based metrics for the Rocket Science dataset to evaluate the world model's in-game physics understanding, and confirm our main findings on a second game, ViZDoom. The project page can be found at \url{https://kyutai.org/beyondpixels}.
\end{abstract}

\section{Introduction}
World models are rapidly arising as a means to build general intelligence from visual signal, departing from the language-based understanding of vision-language models:  Given an action and a world state, typically input as a video frame, a world model's task is to predict the next world state.
A core appeal of this paradigm is that training world models only requires raw videos with actions sequences as inputs, no dense language annotations nor task-specific physics simulations, etc.
The growing amount of video data available has unlocked world modeling for several applications such as navigation~\citep{bar2024navigationworldmodels,hafner2024masteringdiversedomainsworld}, robotics~\citep{yang2024learninginteractiverealworldsimulators,hou2026worldmodelrobotlearning} and video games~\citep{bruce2024genie,alayaworldteam2026alayaworldlonghorizonplayablevideo}.
Nevertheless, video world models exhibit two drawbacks: 
\textbf{First,} they rely on a learned autoencoder to build a latent space in which the transition model can then operate. 
Thus training a world model is often a complex two-stage process which is inherently suboptimal as the encoder is typically trained for reconstruction and there is no guarantee that the resulting latents are amenable to world modeling. %
In fact, defining the properties of a good latent space for world model is an open problem~\citep{maes2026leworldmodelstableendtoendjointembedding,garrido2026learninglatentactionworld} and the literature displays a wide range of solutions such as  VLMs~\citep{panteam2026panworldmodelgeneral}, generative video models encoder~\citep{shin2026motionstreamrealtimevideogeneration,zhang2026worldinworld} %
or representation autoencoders~\citep{zheng2026diffusion,porcher2026flowwm}.  
\textbf{Second} the resulting latent space is neither interpretable nor controllable as-is, as they lack any prior that language-based modeling could bring. This also makes evaluating world models difficult as we cannot easily assess their understanding of physics or other world properties from pixels: The only reliable evaluation becomes training a policy in the world model and evaluating its performance, which adds another complex phase to the training pipeline.
To address those issues, a growing body of work is advocating for state-centric world models, incorporating explicit structure in the latent space in the form of 3D representations~\citep{liu2024physgenrigidbodyphysicsgroundedimagetovideo,meng2026marionettepredictingworldstates} or game states~\citep{Menapace_2024,lin2026stateplaystateawaregameworld} for example, which can later be controllable by a human or program~\citep{shang2026phizeroworldmodelbuilt}.

In this work, we build on MIRA~\citep{mira}, a recent real-time multiplayer world model of the highly dynamic environment of the game Rocket League.
As a result, we provide a controlled study of leveraging explicit game state information in video world models, comparing video, state-centric and dual-stream models trained alike, across several axes: modeling, efficiency, interpretability, controllability and data needs. We repeat the main comparison on a second game, ViZDoom. 
To foster reproducibility, we also release our models and newly generated synthetic datasets for this study.
Our contributions are as follows:

\noindent\textbullet\quad \textbf{Modeling;} We explore two paradigms to combine explicit states with video streams: First, a state-centric world model that decouples state transitions from rendering (SCWM). Second, we propose a dual-stream model which jointly trains states and pixel frames as two separate flow matching processes which communicate via cross-attention (DSWM). We show through varied experiments that these two models enable different trade-off in terms of  performance and controllability. 

\noindent\textbullet\quad\textbf{Efficiency;} Decoupling pixel rendering from learning state transitions allows for modeling the dynamics of the world with a smaller model and little loss of performance. This is particularly useful for Reinforcement Learning (RL) settings where policies can be learned directly in the state space, without the need for decoding pixels. %

\noindent\textbullet\quad \textbf{Interpretability and Evaluation;} Evaluating the generated video for in-game physics grounding or temporal consistency is difficult and often requires extracting side information such as 3D or depth maps~\citep {upadhyay2026worldbenchbenchmarkingphysicalunderstanding}. Modeling the states allows us to define explicit metrics in that space, with a clear interpretation on how they contribute to the plausibility of the current world.

\noindent\textbullet\quad\textbf{Controllability;} Foundation models exhibit growing knowledge of the world such as 3D modeling or understanding of physics~\citep{dai2026fargpt6astragoevaluating,zhang2026unexpectedrobotpolicyearly}. We show that they can be used to guide synthetic data generation in our simple structured game state, enabling novel action synthesis (\hCref{app:novelbehavior}) as well as data augmentations to combat policy bias (\hCref{sec:controllable}). 

\noindent\textbullet\quad\textbf{Mixed supervision;} The dual-stream model can learn from unpaired data, reducing the need for data with states annotation, as it can also leverage raw videos: With 10\% of the clips paired, it stays within 0.4 gFID of the fully paired model with the same state error (\hCref{sec:supervision-study}, \hCref{app:supervision-study}).

\section{Related Work}
The term \textit{world model} was popularized by \citet{ha2018worldmodels}, who learn a latent transition model of an environment and train a controller entirely inside its imagined rollouts.
Its usage has since broadened to predicting in pixel space~\citep{brooks2024sora}, in a learned latent space~\citep{hafner2024masteringdiversedomainsworld}, or in a structured state space~\citep{meng2026marionette}.
This work spans all three categories.

\textbf{Video World Models as Game Simulators.}
A large body of work study world models in the video games domain, by learning to render the game conditioned on player input actions~\citep{bruce2024genie,alonso2024diamond,decart2024oasis,li2025hunyuangamecraft,robbyant2026lingbotworld,wang2026matrixgame3}. In this regime, efficiency is often a key constraint as the end model can be used as either an interactive simulation for human users (real-time constraint) or a simulation environment to train policies (the faster the better).
Hence recent efforts mostly target real-time generation and long-horizon consistency~\citep{robbyant2026lingbotworld,wang2026matrixgame3,qian2026matrixgame35}, and multiplayer settings such as two-player Minecraft~\citep{savva2026solaris} or four-player Rocket League~\citep{mira}.
In all these models, the game state (e.g. positions, scores) is implicitly captured in the latent space, which makes it hard to inspect, edit or evaluate.

\textbf{State-based World Models.}
Several works make the state of the world explicit, similar to our \pwm{}, but  differ in how much of the state they model, or how they predict and render it.
For instance in Magpie~\citep{zhan2026magpie}, the dynamics are not learned at all: A conventional game engine runs the state transitions and only the rendering is generative.
Another line of work relies on dedicated 3D machinery: Promptable Game Models~\citep{menapace2023promptable} render player poses with a compositional NeRF, and Marionette~\citep{meng2026marionette} predicts 3D skeletons, converts them to geometry with a handcrafted renderer, then paints the appearance with video diffusion.
Both are tied to the geometry of their domain, while our renderer is a generic network that decodes frames directly from a low-dimensional state vector.
Other works make only part of the state explicit and leave the rest to a pixel-based world model, e.g. the state needed for NPC decisions~\citep{deng2026worldmind}, scores and game events~\citep{chen2025modelasgame}, a global state used to retrieve past frames~\citep{chen2025vrag}, or an editable level map~\citep{po2026multigen}.
Closest to our \pwm{} is a recent commercial model, Agora-1~\citep{odyssey2026agora} (and its follow-up Agora-2~\citep{odyssey2026agora2}), which learns the dynamics of the full internal state of a multiplayer shooter (e.g. positions, health) and renders it with a separate diffusion model. 
Finally, explicit states also make world models easier to evaluate: \citet{shin2026trackunobserved} use them to show that video world models lose track of hidden state over long horizons, even when their outputs look plausible.

\textbf{Multi-stream world models.}
Our \dswm{} models video and game states as two time-aligned streams, a design shared with world-action models (WAMs), which predict future actions jointly with future frames, integrating the world model with a policy~\citep{kim2026cosmospolicy,zhu2025uwm,wu2024ivideogpt}.
In the taxonomy of \citet{wang2026wamsurvey}, our \dswm{} falls under joint diffusion-based multi-stream models such as UWM, which also uses an independent noise level per modality, except its second stream models game states rather than actions.
Parallel streams are also used outside of video and action conditioning for instance for joint audio-video generation in LTX-2~\citep{hacohen2026ltx2}, speech-text models~\citep{moshi}, jointly generating video with motion~\citep{chefer2025videojamjointappearancemotionrepresentations}.
Closest to our work, StatePlay~\citep{lin2026stateplaystateawaregameworld} adds a state stream to model  the global game state (e.g. health of players) to a pretrained Wan2.2-5B, with tied noise levels for both streams. In contrast, our separate noise levels (\hyperref[sec:dswm]{Sec.~\ref{sec:dswm}}) enable inverse rendering, frame rendering and mixed supervision (\hCref{sec:supervision-study} and \hCref{app:mixed-supervision}).

\section{Grounding a world model with state-centric information}
\label{sec:arch}

\begin{figure}[tbh]
\centering
\setlength{\tabcolsep}{1pt}
\ifdefined\rollcol\else\newlength{\rollcol}\newlength{\rollrow}\fi
\setlength{\rollcol}{\dimexpr(\linewidth-1em-12\tabcolsep)/5\relax}
\setlength{\rollrow}{\dimexpr\rollcol*9/16\relax}
\begin{tabular}{@{}c*{5}{c}@{}}
\raisebox{-.5\height}{\rotatebox{90}{\makebox[\rollrow][c]{\scriptsize Rendered}}} & \raisebox{-.5\height}{{\setlength{\fboxsep}{0pt}\setlength{\fboxrule}{0.4pt}\fbox{\includegraphics[width=\dimexpr\rollcol-0.8pt\relax]{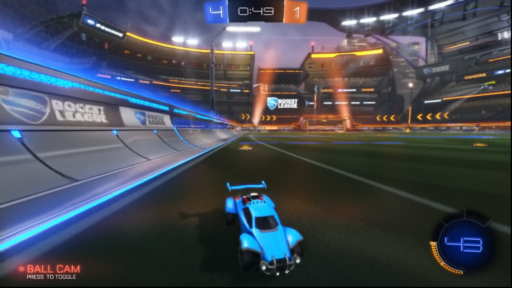}}}} & \raisebox{-.5\height}{{\setlength{\fboxsep}{0pt}\setlength{\fboxrule}{0.4pt}\fbox{\includegraphics[width=\dimexpr\rollcol-0.8pt\relax]{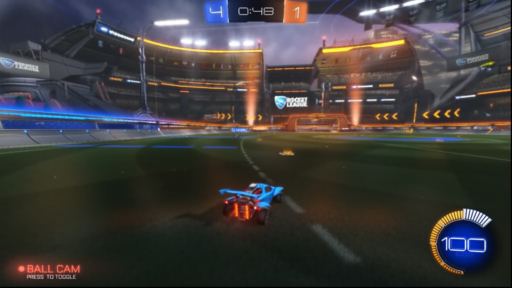}}}} & \raisebox{-.5\height}{{\setlength{\fboxsep}{0pt}\setlength{\fboxrule}{0.4pt}\fbox{\includegraphics[width=\dimexpr\rollcol-0.8pt\relax]{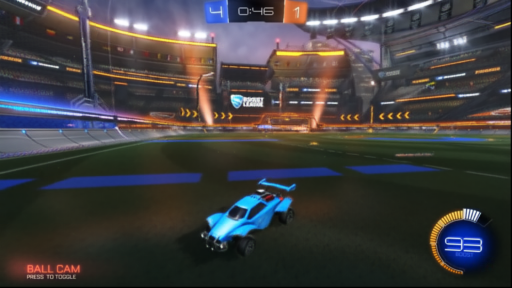}}}} & \raisebox{-.5\height}{{\setlength{\fboxsep}{0pt}\setlength{\fboxrule}{0.4pt}\fbox{\includegraphics[width=\dimexpr\rollcol-0.8pt\relax]{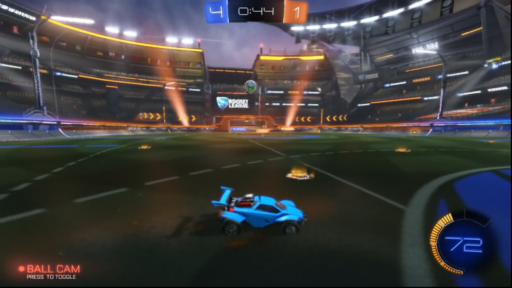}}}} & \raisebox{-.5\height}{{\setlength{\fboxsep}{0pt}\setlength{\fboxrule}{0.4pt}\fbox{\includegraphics[width=\dimexpr\rollcol-0.8pt\relax]{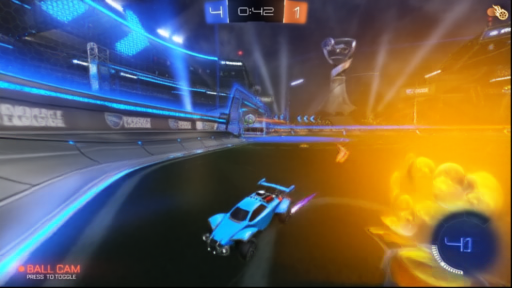}}}} \\ \noalign{\vskip 3pt}
\raisebox{-.5\height}{\rotatebox{90}{\makebox[\rollrow][c]{\scriptsize States}}} & \raisebox{-.5\height}{{\setlength{\fboxsep}{0pt}\setlength{\fboxrule}{0.4pt}\fbox{\includegraphics[width=\dimexpr\rollcol-0.8pt\relax]{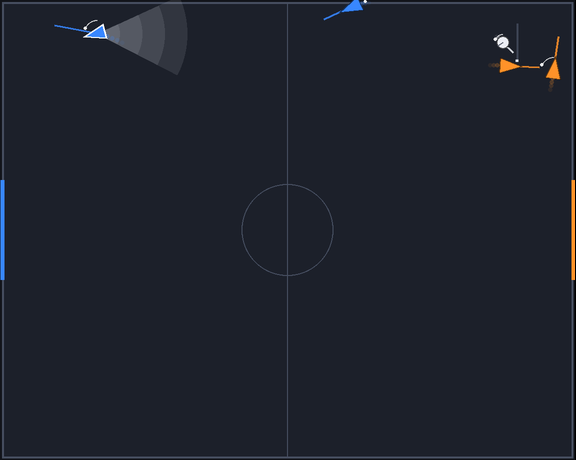}}}} & \raisebox{-.5\height}{{\setlength{\fboxsep}{0pt}\setlength{\fboxrule}{0.4pt}\fbox{\includegraphics[width=\dimexpr\rollcol-0.8pt\relax]{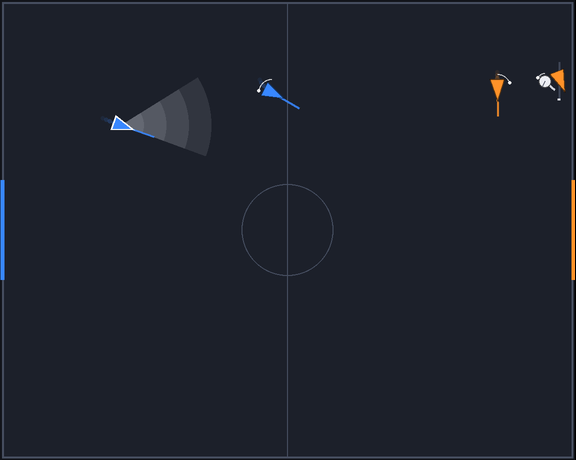}}}} & \raisebox{-.5\height}{{\setlength{\fboxsep}{0pt}\setlength{\fboxrule}{0.4pt}\fbox{\includegraphics[width=\dimexpr\rollcol-0.8pt\relax]{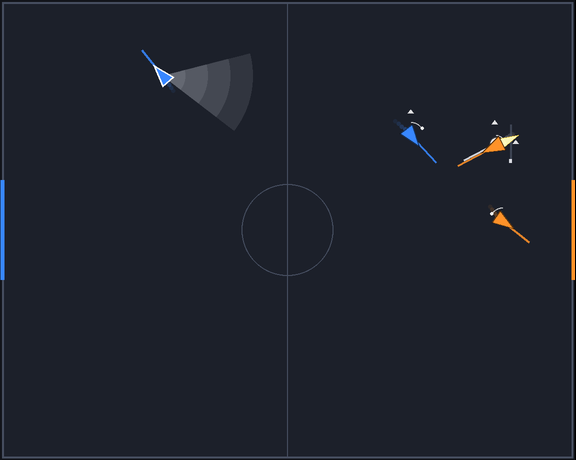}}}} & \raisebox{-.5\height}{{\setlength{\fboxsep}{0pt}\setlength{\fboxrule}{0.4pt}\fbox{\includegraphics[width=\dimexpr\rollcol-0.8pt\relax]{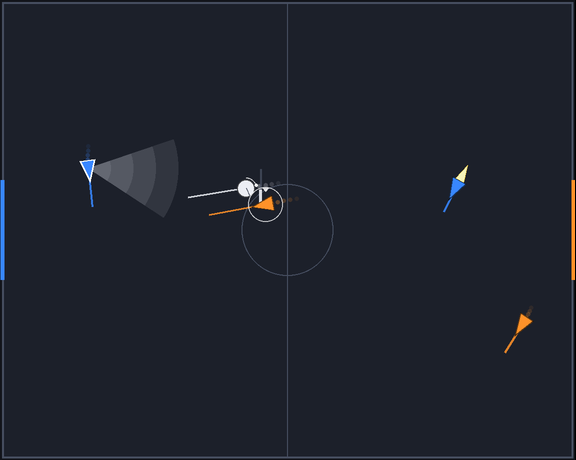}}}} & \raisebox{-.5\height}{{\setlength{\fboxsep}{0pt}\setlength{\fboxrule}{0.4pt}\fbox{\includegraphics[width=\dimexpr\rollcol-0.8pt\relax]{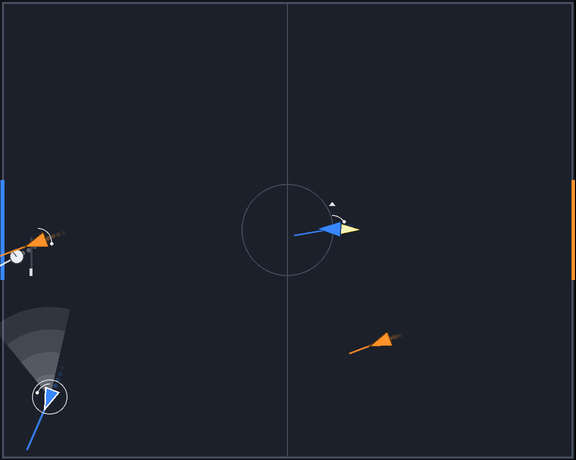}}}} \\ \noalign{\vskip 3pt}
 & \scriptsize prompt & \scriptsize +3.0\,s & \scriptsize +6.0\,s & \scriptsize +9.0\,s & \scriptsize +12.0\,s
\end{tabular}
\caption{\textbf{A \pwm{} rollout.} The transition model generates states (\textbf{bottom}) while the neural  renderer generate video rollouts (\textbf{top}) conditioned on the state stream and past video frames.}
\label{fig:renderer_rollout}
\end{figure}

We study the problem of modeling video paired with a stream of corresponding explicit physical state, conditioned on actions.
In our experimental setting, we use the Rocket Science dataset~\citep{mira} consisting of clips from the game Rocket League.
The videos are obtained by pitting 4 Nexto bots~\citep{rolvarild2021necto} against each other in 2v2 matches.
The game state is  a 117-dimensional vector and includes the position, velocity, and orientation of each car and the ball (see \hCref{app:data}).
Notably, the video stream is only a partial view of the game state as all information may not be visible from the camera of the \emph{ego car}, i.e.\ the player whose view is recorded.

Formally, given an input video with frames extracted at a fixed interval, $x_{1:t}$ and corresponding physical states $s_{1:t}$, our goal is to learn a \textit{world model} predicting the next frame and state in the sequence given an input action from one player (the ego car) $p(x_{t+1}, s_{t+1} \mid x_{\leq t}, s_{\leq{t}}, a_{\leq t})$. 
Under these notations, we distinguish three types of world models: 

\textbf{Video World Model (\vwm).} A \vwm{} only models video, without using explicit states.
The prevalent approach is to learn world dynamics directly in a learned latent space: %
\begin{align}
z_0 = \operatorname{enc}(x_0), \qquad
z_{t+1} \sim w_V(\cdot \mid z_{\leq t}, a_t), \qquad
x_{t+1} = \operatorname{dec}(z_{t+1})
\label{eq:mira}
\end{align}
The model is trained in two stages: First, train the codec ($\operatorname{enc}(\cdot)$ and $\operatorname{dec}(\cdot)$) as an autoencoder. Then, freeze it and train the latent world model $w_V$.

\textbf{State-Centric World Model (\pwm) (\hCref{sec:scwm}).} In this approach, we explicitly separate the task of modeling pixels from modeling the dynamics of the world in the known explicit state space: %
\begin{align}
s_{t+1} \sim w_T(\cdot \mid s_{\leq t}, a_t), \qquad z_{t+1} \sim r(\cdot \mid z_{\leq t}, s_{t+1}), \qquad x_{t+1} = \operatorname{dec}(z_{t+1})
\end{align}
where $w_T$ is a transition model predicting the dynamics directly in the state space,
$r$ is a learned renderer mapping a state to a frame given past latent frames, and
$\operatorname{dec}(\cdot)$ is defined as in \hCref{eq:mira}.
At training, $r$ sees latent frames and states, while $w_T$ only sees states and actions. At inference, we only assume a short prompt $s_0\dots s_n$ is known and $w_T$ then generates all subsequent states in the sequence while $r$ renders them to pixels. 

\textbf{Dual-Stream World Model (\dswm) (\hCref{sec:dswm}).} Building on the video world model, we  introduce a dual-stream world model where the states and frames are modeled as two generative processes that are trained jointly and communicate via cross-attention:
\begin{align}
z_t = \operatorname{enc}(x_t), \qquad
(s_{t+1}, z_{t+1}) \sim w_D(\cdot, \cdot \mid s_t, z_t, a_t), \qquad
x_{t+1} = \operatorname{dec}(z_{t+1})
\end{align}
where $\operatorname{enc}(\cdot)$ and $\operatorname{dec}(\cdot)$ are the same as in \hCref{eq:mira}.

\label{sec:codec}

\label{sec:vwm}
We follow MIRA's architecture choices for the video world model: First, for both \dswm{} and \vwm{} we use DINOv3~\citep{simeoni2025dinov3} with a light projector head as  the encoder $\operatorname{enc}$, while the decoder $\operatorname{dec}$ is trained from scratch.
The resulting encoder yields a $32\times$ spatial and $2\times$ temporal compression rate: A $512\times 288$ video at 20 fps is encoded as $16 \times 9$ latents at 10 fps.
Second, the \vwm{} is a flow matching model~\citep{lipman2023flowmatching} trained using diffusion forcing~\citep{chen2024diffusion}. Unlike MIRA, we train on single-view data rather than four player views: In single-view, the input and output spaces become smaller, but the amount of hidden information  increases, as the other cars  are not visible on the video stream most of the time, increasing the difficulty of the task.

\begin{figure}[tbh]
  \centering
  \resizebox{\textwidth}{!}{\providecommand{\figbf}{\fontseries{\bfdefault}\selectfont}
\begin{tikzpicture}[
  font=\sffamily, text=ink, >=Stealth,
  box/.style={rounded corners=3.5pt, draw, line width=0.8pt, align=center, inner sep=3pt,
              drop shadow={shadow xshift=0pt, shadow yshift=-1pt, opacity=0.12, fill=ink}},
  sym/.style={rounded corners=2.5pt, draw, line width=0.8pt, text=ink,
              minimum width=0.95cm, minimum height=0.60cm, inner sep=0pt,
              font=\fontsize{8}{9}\selectfont},
  vidsym/.style={sym, draw=vid, fill=vidfl},
  sttsym/.style={sym, draw=stt, fill=sttfl},
  actsym/.style={rounded corners=2.5pt, draw=act, fill=actfl, text=act,
                 minimum width=1.02cm, minimum height=0.46cm, inner sep=0pt,
                 font=\fontsize{7}{8}\selectfont},
  pill/.style={rounded corners=2pt, draw=trn, line width=0.7pt, fill=white, align=center,
               minimum width=1.9cm, text width=1.7cm, minimum height=0.58cm, inner sep=2pt,
               text=trn, font=\sffamily\fontsize{6.3}{7.2}\selectfont,
               drop shadow={shadow xshift=0pt, shadow yshift=-0.6pt, opacity=0.08, fill=ink}},
  pillcross/.style={pill, draw=stt!75, text=stt},
  repframe/.style={rounded corners=4pt, draw=trn!40, line width=0.6pt,
                   dash pattern=on 2pt off 1.6pt, fill=trnfl, fill opacity=0.35},
  flow/.style={-{Stealth[length=1.7mm,width=1.7mm]}, line width=0.9pt, draw=muted},
  condflow/.style={-{Stealth[length=1.5mm,width=1.5mm]}, line width=0.7pt, draw=act,
                   dash pattern=on 1.4pt off 1.1pt},
  crossflow/.style={-{Stealth[length=1.5mm,width=1.5mm]}, line width=0.7pt, draw=stt,
                    dash pattern=on 1.4pt off 1.1pt},
  capt/.style={text=muted, font=\sffamily\itshape\fontsize{5.6}{6.6}\selectfont, align=center},
  tag/.style={text=muted, font=\sffamily\itshape\fontsize{5.6}{6.6}\selectfont},
  title/.style={text=ink, align=center, font=\sffamily\figbf\fontsize{7.6}{9}\selectfont},
  symlab/.style={text=trn, font=\fontsize{8}{9}\selectfont},
]

\newcommand{\stk}[4]{%
  \foreach \o in {0.16,0.08}{%
    \draw[rounded corners=2.5pt, draw=#3!45, fill=#4, line width=0.5pt]
      (#1-0.475+\o,#2-0.30+\o) rectangle (#1+0.475+\o,#2+0.30+\o);}}
\newcommand{\repeatframe}[4]{%
  \draw[repframe] (#1-#4,#2) rectangle (#1+#4,#3);}
\newcommand{\repeattag}[4]{%
  \node[tag, anchor=south east, inner sep=1pt] at (#1+#3,#2+0.03) {#4};}
\newcommand{\upa}[3]{\draw[flow] (#1,#2) -- (#1,#3);}

\def\ph{0.29}    %
\def\pitch{0.95} %
\def\topPad{0.185} %
\def\fhw{1.13}   %
\def\dhw{2.23}   %
\def\condGap{0.70} %
\def\symh{0.30}  %

\def\outArrowEnd{4.99}
\pgfmathsetmacro{\outY}{\outArrowEnd+\symh}
\def\symlabY{6.10}
\def\titleY{6.47}

\def\cA{0}
\node[title] at (\cA,\titleY) {(a) Video World Model};
\node[symlab] at (\cA,\symlabY) {$w_V$};

\stk{\cA}{0}{vid}{vidfl}
\node[vidsym] (aIn) at (\cA,0) {$z_t$};
\draw[flow] (\cA,\symh) -- (\cA,0.86);

\pgfmathsetmacro{\aPone}{0.86+\pitch/2}      %
\pgfmathsetmacro{\aPtwo}{\aPone+\pitch}      %
\pgfmathsetmacro{\aPthree}{\aPtwo+\pitch}    %
\pgfmathsetmacro{\aTop}{\aPthree+\ph+\topPad}
\repeatframe{\cA}{0.86}{\aTop}{\fhw}
\node[pill] (aSpat) at (\cA,\aPone) {Spatial Self-Attn};
\upa{\cA}{\aPone+\ph}{\aPtwo-\ph}
\node[pill] (aTemp) at (\cA,\aPtwo) {Temporal Attn\\(1/4 layers)};
\upa{\cA}{\aPtwo+\ph}{\aPthree-\ph}
\node[pill] (aMlp) at (\cA,\aPthree) {MLP};
\repeattag{\cA}{\aTop}{\fhw}{$\times$16}

\node[actsym] (aAct) at (\cA-\fhw-\condGap,\aPone) {$a_t,\tau$};
\draw[condflow] (aAct.east) -- (\cA-\fhw,\aPone);

\draw[flow] (\cA,\aTop) -- (\cA,\outArrowEnd);
\node[vidsym] (aOut) at (\cA,\outY) {$z_{t+1}$};

\def\cB{3.97}
\node[title] at (\cB,\titleY) {(b) Transition model (SCWM)};
\node[symlab] at (\cB,\symlabY) {$w_T$};

\stk{\cB}{0}{stt}{sttfl}
\node[sttsym] (bIn) at (\cB,0) {$s_t$};
\draw[flow] (\cB,\symh) -- (\cB,0.86);

\pgfmathsetmacro{\bPone}{0.86+\pitch/2}
\pgfmathsetmacro{\bPtwo}{\bPone+\pitch}
\pgfmathsetmacro{\bTop}{\bPtwo+\ph+\topPad}
\repeatframe{\cB}{0.86}{\bTop}{\fhw}
\node[pill] (bAttn) at (\cB,\bPone) {Causal Self-Attn\\(per-entity)};
\upa{\cB}{\bPone+\ph}{\bPtwo-\ph}
\node[pill] (bMlp) at (\cB,\bPtwo) {MLP};
\repeattag{\cB}{\bTop}{\fhw}{$\times$10}

\node[actsym] (bAct) at (\cB-\fhw-\condGap,\bPone) {$a_t,\tau$};
\draw[condflow] (bAct.east) -- (\cB-\fhw,\bPone);

\draw[flow] (\cB,\bTop) -- (\cB,\outArrowEnd);
\node[sttsym] (bOut) at (\cB,\outY) {$s_{t+1}$};

\def\cC{8.20}
\node[title] at (\cC,\titleY) {(c) Neural Renderer (SCWM)};
\node[symlab] at (\cC,\symlabY) {$r$};

\stk{\cC}{0}{vid}{vidfl}
\node[vidsym] (cIn) at (\cC,0) {$z_t$};
\draw[flow] (\cC,\symh) -- (\cC,0.86);

\pgfmathsetmacro{\cPone}{0.86+\pitch/2}      %
\pgfmathsetmacro{\cPtwo}{\cPone+\pitch}      %
\pgfmathsetmacro{\cPthree}{\cPtwo+\pitch}    %
\pgfmathsetmacro{\cPfour}{\cPthree+\pitch}   %
\pgfmathsetmacro{\cTop}{\cPfour+\ph+\topPad}
\repeatframe{\cC}{0.86}{\cTop}{\fhw}
\node[pill] (cSpat) at (\cC,\cPone) {Spatial Self-Attn};
\upa{\cC}{\cPone+\ph}{\cPtwo-\ph}
\node[pill] (cTemp) at (\cC,\cPtwo) {Temporal Attn\\(1/4 layers)};
\upa{\cC}{\cPtwo+\ph}{\cPthree-\ph}
\node[pillcross] (cCross) at (\cC,\cPthree) {State Cross-Attn};
\upa{\cC}{\cPthree+\ph}{\cPfour-\ph}
\node[pill] (cMlp) at (\cC,\cPfour) {MLP};
\repeattag{\cC}{\cTop}{\fhw}{$\times$16}

\node[actsym] (cTau) at (\cC-\fhw-\condGap,\cPone) {$\tau$};
\draw[condflow] (cTau.east) -- (\cC-\fhw,\cPone);

\stk{\cC-\fhw-1.0}{\cPthree}{stt}{sttfl}
\node[sttsym] (cState) at (\cC-\fhw-1.0,\cPthree) {$\textcolor{blue}{s_{t+1}}$};
\draw[crossflow] (cState.east) -- (cCross.west);

\draw[flow] (\cC,\cTop) -- (\cC,\outArrowEnd);
\node[vidsym] (cOut) at (\cC,\outY) {$z_{t+1}$};

\def\cD{13.27}
\def\cDv{\cD-1.1}  %
\def\cDs{\cD+1.1}  %
\node[title] at (\cD,\titleY) {(d) Dual-Stream World Model};
\node[symlab] at (\cD,\symlabY) {$w_D$};

\stk{\cDv}{0}{vid}{vidfl}
\node[vidsym] (dInV) at (\cDv,0) {$z_t$};
\draw[flow] (\cDv,\symh) -- (\cDv,0.86);
\stk{\cDs}{0}{stt}{sttfl}
\node[sttsym] (dInS) at (\cDs,0) {$s_t$};
\draw[flow] (\cDs,\symh) -- (\cDs,0.86);

\pgfmathsetmacro{\dPone}{0.86+\pitch/2}      %
\pgfmathsetmacro{\dPtwo}{\dPone+\pitch}      %
\pgfmathsetmacro{\dPcross}{\dPtwo+\pitch}    %
\pgfmathsetmacro{\dPmlp}{\dPcross+\pitch}    %
\pgfmathsetmacro{\dTop}{\dPmlp+\ph+\topPad}
\pgfmathsetmacro{\dStateMid}{(\dPone+\dPtwo)/2}
\pgfmathsetmacro{\dStateH}{\pitch+2*\ph}
\repeatframe{\cD}{0.86}{\dTop}{\dhw}

\node[pill] (dAttnV) at (\cDv,\dPone) {Spatial Self-Attn};
\upa{\cDv}{\dPone+\ph}{\dPtwo-\ph}
\node[pill] (dTempV) at (\cDv,\dPtwo) {Temporal Attn\\(1/4 layers)};
\node[pill, minimum height=\dStateH cm]
  (dAttnS) at (\cDs,\dStateMid) {Causal Self-Attn\\(per-entity)};
\upa{\cDv}{\dPtwo+\ph}{\dPcross-\ph}
\upa{\cDs}{\dStateMid+\dStateH/2}{\dPcross-\ph}
\node[pillcross, minimum width=4.1cm, text width=3.9cm] (dCross) at (\cD,\dPcross) {Mutual Cross-Attention};
\upa{\cDv}{\dPcross+\ph}{\dPmlp-\ph}
\upa{\cDs}{\dPcross+\ph}{\dPmlp-\ph}
\node[pill] (dMlpV) at (\cDv,\dPmlp) {MLP};
\node[pill] (dMlpS) at (\cDs,\dPmlp) {MLP};
\repeattag{\cD}{\dTop}{\dhw}{$\times$16}

\node[actsym] (dAct) at (\cD-\dhw-\condGap,\dPone) {$a_t,\tau$};
\draw[condflow] (dAct.east) -- (\cD-\dhw,\dPone);

\draw[flow] (\cDv,\dTop) -- (\cDv,\outArrowEnd);
\node[vidsym] (dOutV) at (\cDv,\outY) {$z_{t+1}$};
\draw[flow] (\cDs,\dTop) -- (\cDs,\outArrowEnd);
\node[sttsym] (dOutS) at (\cDs,\outY) {$s_{t+1}$};

\end{tikzpicture}}
  \caption{\label{fig:arch-details} \textbf{Illustration of the inner transformer mechanisms for all models.} \textbf{(a)} In \vwm{}, spatial attention (within one frame) and temporal attention (over a sliding window of past frames) are decoupled for efficiency purposes. The player action is fed via AdaLN in the spatial self-attention. For SCWM,  the transition model \textbf{(b)} only models temporal attention over each dimension of the state independently and is also action-conditioned via AdaLN. The neural renderer \textbf{(c)} uses the same spatial-temporal decoupling and a dedicated cross-attention layer for conditioning on the state.
  \textbf{(d)} Finally, \dswm{} models both states and frames as two parallel streams interacting via cross-attention.}
\end{figure}
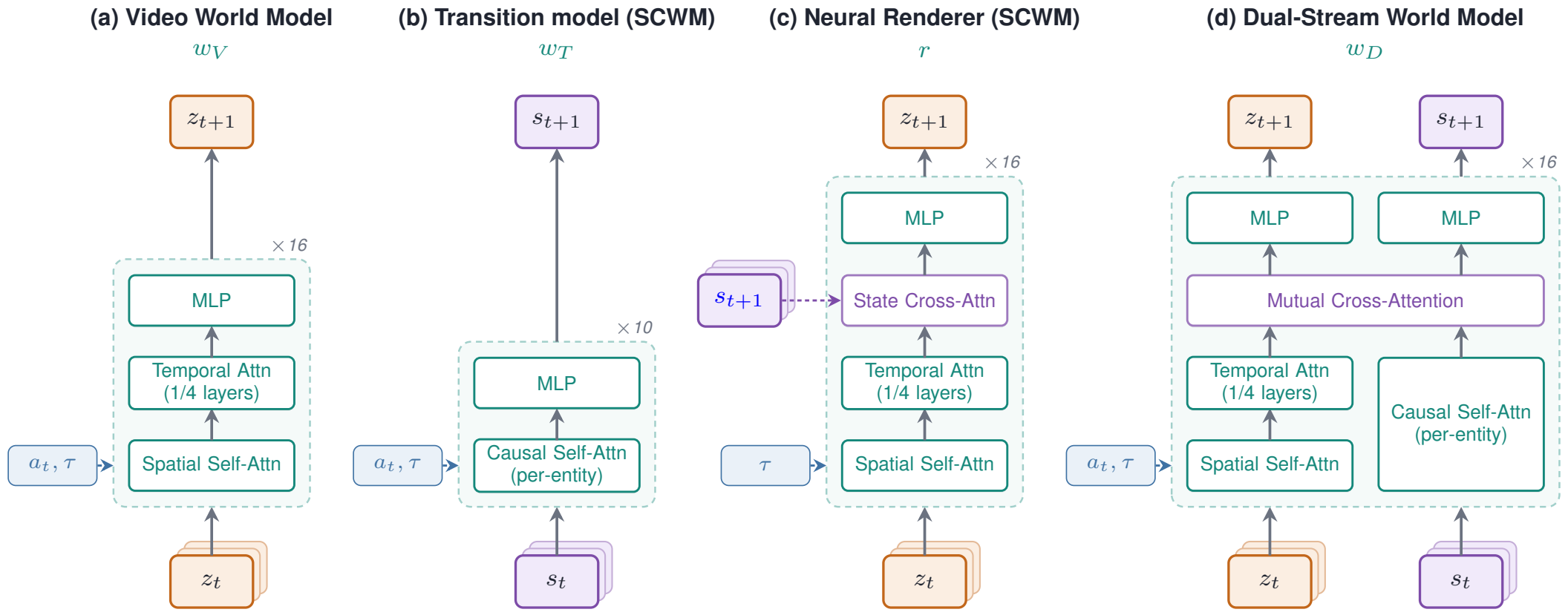

\subsection{State-Centric World Model}
\label{sec:scwm}
\pwm{} decouples the rendering process from modeling the state dynamics.
There are two core challenges: \textbf{(i)} For the rendering, some aspects may not be contained in the state (e.g. appearance of background decor) which raises the questions of how to model this uncertainty while preserving temporal coherence of the video. \textbf{(ii)} For world modeling, it is not clear what is the optimal way to encode the state information into a single latent  and how to inject it in the transition model. 

\textbf{Modeling transitions in the state space (\hCref{fig:arch-details} (b)).} 
The transition model $w_T$ is trained using flow matching. It takes as input the current state $s_{t}$  and predicts the \textit{difference} $s_{t+1} - s_{t}$: As shown in \hCref{sec:ablationtransition}, we find that this yields better performance than directly predicting  $s_{t+1}$.
We first normalize the state difference vector using component-wise statistics computed on the training dataset.
Flow matching noise is then applied to this normalized vector, and a small module tokenizes the vector into four tokens, one per car.
Each token carries information about the state of its respective car, the global state of the game and the state of the ball. 
Finally, a prediction head decodes each car token independently into the corresponding states. The ball state and the global score are independently decoded from each car token and averaged to obtain the final prediction (\hCref{app:architecture-details}).
The sequence of states is then fed into a DiT~\citep{peebles2023dit} conditioned on actions via AdaLN-Zero.
As shown  in \hCref{sec:ablationtransition}, teacher forcing performs better than diffusion forcing for training the transition model.
This means that, in each training step, we concatenate the clean states $s_{1:T}$ and the noised states $\delta^{\tau}_{1:T}$, where $\delta_t = s_t - s_{t-1}$ is the normalized state difference and $\delta^{\tau}_t$ is its noised version at flow matching time $\tau$.
Each timestep $\delta^{\tau}_{t}$ attends to the clean past $s_{1:t-1}$ and to itself. 

\textbf{Neural renderer (\hCref{fig:arch-details} (c)).} 
\label{sec:renderer}
The renderer $r$ is a flow-matching model trained with diffusion forcing to generate a frame, conditioned on the game state and past frames.
For videos, we work in the latent space of DINOv3, same as for our \vwm{} baseline.
To tokenize the states, the neural renderer uses a slightly different module than the transition model, yielding seven tokens per timestep: Four for cars, one for the ball, one for global game information and one learned arena token.
The conditioning on states then enters the renderer via cross-attention in every block, while the diffusion timestep is fed through AdaLN-Zero. As in the \vwm{}, self-attention is decoupled as spatial attention within one frame, and causal temporal attention over a sliding context window.
At inference time, the neural renderer takes as input the state trajectories predicted by the transition model.
We also apply RoPE-like positional embedding to the keys of the state tokens during cross-attention.
See \hCref{app:rope} and \hCref{tab:renderer-rope}. 

\subsection{Dual-Stream World Model}
\label{sec:dswm}

\dswm{} (\hCref{fig:arch-details} (d))  can be seen as  an end-to-end combination of  the state-centric world model and its renderer, trained with diffusion forcing to jointly denoise a sequence of (state, frame) pairs.
The video and states are processed in separate streams and communicate via cross-attention layers.

\textbf{Encoding the states.} Like the transition model of \pwm{}, the state stream  predicts state differences $s_{t+1} - s_{t}$. For its input, we investigate two designs: Absolute state $s_{t}$, like in \pwm{}, or keeping the relative formulation throughout the stream, $s_{t} - s_{t-1}$. 
In the latter case, we also provide the model with the clean past state $s_{t-1}$ as \textit{anchor state}  in order to be able to recover the absolute state. The anchor approach can be thought of as a compressed version of the teacher-forcing used in the transition model, except the noisy state at step $t$ is co-located with the clean state for step $t-1$ rather than being separate. As shown in \hCref{tab:dswm-state-encoding}, the relative approach gives better state accuracy, drift and PSNR than the absolute one.

\textbf{Diffusion vs Teacher forcing.} 
We train using diffusion forcing rather than teacher forcing, as the additional memory cost incurred by teacher forcing is prohibitive for the larger \dswm{} model. %
Therefore the model sees past frames and states with various noise levels at training.
At inference time, we can leverage this property to increase the stability of rollouts:
After generating a (frame, state) pair, instead of directly inserting it into the KV cache, we first re-noise it to noise levels $1 - \tau_{frame}$ and $1 - \tau_{state}$ respectively, where 0 is clean and 1 is pure noise (\hCref{app:past-noise}).
Intentionally noising the past forces the model to trust it less, reducing the compounding error.
In practice, we use a noise level of 0 for the frame stream and  0.3 for the states. 

\subsection{Data Generation: \rlsynth}
\label{sec:ameleague}

Game states yield a simple structure which is much easier to manipulate than the video frames. 
Recent foundation models handle structured data well and are showing increasing progress in spatial and 3D understanding, which raises the question of how to leverage them to manipulate and augment such data.
This approach has two benefits: \textbf{(i)} It allows us to generate novel data cheaply, without access to a game or physics engine, many of which are private or require engineering effort to reproduce, \textbf{(ii)} it indirectly injects general knowledge from the foundation model into novel data synthesis. 
Unlike a real physics simulation, however, we have no guarantee that the generated trajectories match the original world. We further address these points in \hCref{app:rlsynth-building}, and  \hCref{app:rlsynth-engine} also compares the final \rlsynth{} with the open-source RocketSim engine. 

Building on this idea, we introduce \rlsynth, a lightweight rule-based physics engine built with a coding agent's assistance using the Rocket Science dataset as a starting point. It can be seen as a simplified game engine, reverse engineered from ground-truth trajectories. The engine was refined over several iterations between which we verify its outputs  against the Rocket Science data.
Internally, \rlsynth{} defines physical constants fitted to the recorded game states. Other constants that short recorded clips cannot measure, such as the arena dimensions and speed caps, were set by the LLM itself from documented game knowledge.
\rlsynth{} outputs a match as a trajectory of game states. A 5-minute match takes only about 1.4\,s to simulate on a single CPU core ($214\times$ real time). Ground-truth actions are generated alongside the states for world model training, by reading off the motion that is produced at every frame. \rlsynth{} does not receive action as inputs and is therefore not interactive by itself. Even when given an action interface, a learned \pwm{} has a 14\% lower state error (0.195 vs.\ 0.228, \hCref{app:rlsynth-wm}). %
In addition to the engine, we also define  \textit{player profiles} which can be seen as a lightweight form of policies. We first define a SynthRoSc player calibrated to mimic the original policy induced by the Rocket Science dataset. 
We also generate a diverse random zoo of player profiles, SynthZoo (\hCref{app:rlsynth-zoo}), with two goals in mind: \textbf{(i)} To add more trajectory diversity, as a form of data augmentation and reduce the aforementioned policy bias (\hCref{sec:controllable}), and \textbf{(ii)} to introduce novel actions in the state space, relying on the LLM agent's knowledge to generate out-of-distribution behaviors (\hCref{app:novelbehavior}). 

\label{sec:meth}
\section{Experiments}
\label{sec:expsetup}

\subsection{Main Experiments}
\label{app:results}

We train on the public Rocket Science (RoSc) dataset, consisting of $\sim$15.8k 2v2 Rocket League matches totaling roughly 2k hours, hence 8k hours of single-player data. 
We train our models at $512\times 288$ resolution, with state and actions sampled at 10 fps. The video itself runs at  20 fps but is compressed to 10 fps latents by the encoder  before entering the model backbone. 

We train a \vwm{}, \pwm{} and \dswm{} with comparable model size of 1.2B parameters.  
The models outputting video frames (\vwm{}, \dswm{} and neural renderer) were trained on the same amount of videos and sampled without guidance, unless explicitly stated. 
The transition model $w_T$ in \pwm{} has only 200M parameters, yielding fast training and a low memory footprint: It sees almost 10 times more 4-second windows than the neural renderer (115M vs. 12M, i.e. more epochs over the same data) in 5 times fewer steps, and still finishes training 3.3 times faster in wall-clock time, using half as many GPUs (45 vs.\ 300 GPU-hours).

\textbf{Metrics.}
At inference, each model auto-regressively unrolls generated trajectories of 12 seconds from an initial context of 4 seconds, sampled from the held-out test split of RoSc. %
The rollouts are compared with the real continuations of the 4 seconds initial context: \textbf{gFID} is the Fréchet distance between Inception features of the frames, \textbf{gFVD} between I3D features of the clips, and \textbf{gFDD} between DINO features. DINO drift is the distance between DINO features of generated and real frames at the same time step, \textbf{gPSNR} their pixel-wise PSNR, and the game-state metrics are the RMSE of the car positions and the ball position error, in unreal units (uu).

\textbf{Main results.}
\hCref{tab:mainresults} compares the three model families on video- and state-based metrics. The \pwm{} beats the \vwm{} on both video metrics (9.59 vs.\ 10.35 gFID, 89.9 vs.\ 102.7 gFVD), and with state guidance  its neural renderer's gFVD further improves to 80.2 (\hCref{app:robustness}).
The \dswm{} matches the \vwm{} on gFVD at a slightly worse gFID, but additionally predicts the game states, estimates its uncertainty and can be used as an inverse renderer (\hCref{sec:uncertainty}). Note that the \pwm{} and \dswm{} are single training runs, that the state-based models are prompted with the true game state of the 4\,s context, including off-screen cars, and that distribution-matching self-forcing brings the \vwm{} to 9.68 gFID and 83.5 gFVD (\hCref{app:robustness}).
In \hCref{app:vizdoom}, we test the same architectures in the domain of the first-person shooter ViZDoom~\citep{kempka2016vizdoom}, where both state-centric models also beat the \vwm{} (15.60 gFID for the \pwm{} and 14.95 for the \dswm{}, against 16.34), and the \dswm{} tracks the game state best. 
As we show in the remainder of the text, state space modelling also enables additional efficiency, uncertainty estimation (\hCref{sec:uncertainty}) and novel action synthesis (\hCref{app:novelbehavior}).
Qualitative samples can be found in \hCref{app:qualitative} and at the \href{https://kyutai.org/beyondpixels}{project page}.
In \hCref{app:robustness}, we report additional results showing this comparison is robust: A \dswm{} resized to the parameter count of the \pwm{} also trails behind the \pwm{} in terms of image quality, and  the comparison results also hold under other sampler settings.

\begin{table}[tbh]
\centering
\footnotesize
\resizebox{\linewidth}{!}{%
\begin{tabular}{llrrrrrr}
\toprule
Model & Params & gFID $\downarrow$ & gFVD $\downarrow$ & DINO drift $\downarrow$ & gPSNR $\uparrow$ & Pos.\ RMSE $\downarrow$ & Ball pos.\ err.\ $\downarrow$ \\
\midrule
\vwm{} & $\approx$1.2B & 10.35 $\pm$ 0.25 & 102.7 $\pm$ 5.8 & 0.222 & 15.04 & -- & -- \\
\pwm{}     & $\approx$1.2B & \textbf{9.59} $\pm$ 0.06 & \textbf{89.9} $\pm$ 1.8 & \textbf{0.215} & 15.36 & \textbf{1{,}979} $\pm$ 7 & \textbf{2{,}825} $\pm$ 22 \\
\dswm{}    & $\approx$1.2B & 10.93 $\pm$ 0.03 & 102.0 $\pm$ 2.2 & \textbf{0.215} & \textbf{15.45} & 2{,}104 $\pm$ 47 & 3{,}186 $\pm$ 114 \\
\bottomrule
\end{tabular}}
\caption{%
\textbf{Main comparison of world model types.}  \pwm{} is built with a 200M transition model and a 1B neural renderer. The parameter count omits the 900M-param DINOv3 encoder used by \vwm, \dswm{} and the neural renderer of \pwm. 
The \pwm{} beats the \vwm{} on both video metrics; the \dswm{} matches the \vwm{} on gFVD within the error bars, and adds states, uncertainty estimates and inverse rendering.
Further finetuning the decoder with a GAN loss roughly halves gFID for every model without changing the gFID ranking (\hCref{sec:decoder}).}
\label{tab:mainresults}
\end{table}

\begin{figure}[tbh]
\centering
\includegraphics[width=0.95\linewidth]{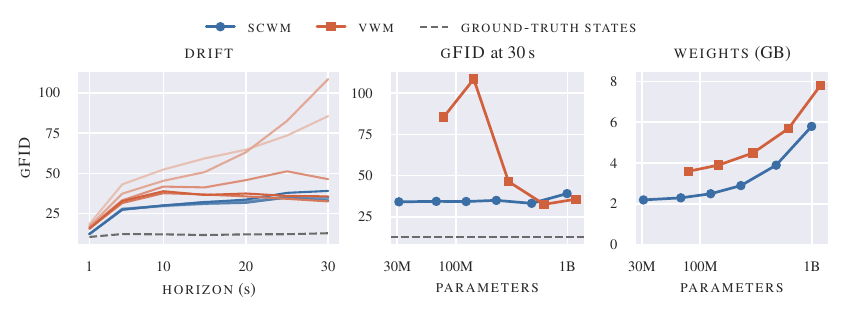}
\vspace{-0.3cm}
\caption{
\textbf{\pwm{} and \vwm{} performance against model size.} On the left, we plot the gFID over a 30\,s rollout for every world model size (lighter = smaller). 
On the right, we display the gFID at the end of the rollout and the memory taken by the total model weights. All results are displayed as a function of the number of parameters, to show the scaling behavior with model size. The \pwm{}'s performance is robust to model size, while \vwm{} at small sizes suffers from high drift: \vwm{} only recovers performance as good as the smallest \pwm{} at around 600M parameters.
}
\label{fig:pwmsize}
\end{figure}

\subsection{Ablation Experiments}

\textbf{Ablation 1: Parameter efficiency of the state-centric world model.} In \hCref{fig:pwmsize}, we vary the latent width of \pwm{} and \vwm{}, and evaluate their gFID drift at different horizons. Notably, the \pwm{} retains  almost the same performance with 31M parameters as with 1B, suggesting it is easier to predict world dynamics in the explicit state latents. %
Using self-forcing~\citep{huang2025selfforcing} (\hCref{tab:sf-trained-through} in the appendix) further improves the state accuracy, action following and gFID of small \pwm{}s trained on simulated data.
In contrast, \vwm{} heavily suffers from drifting at small model sizes, and only stabilizes at around 600M parameters. Even at its best, the \vwm{} only catches up with the 31M \pwm{} in terms of gFID after 25\,s of rollout, and with 20$\times$ more parameters. 

\begin{figure}[tbh]
\centering
\vspace{-0.3cm}
\includegraphics[width=0.95\linewidth]{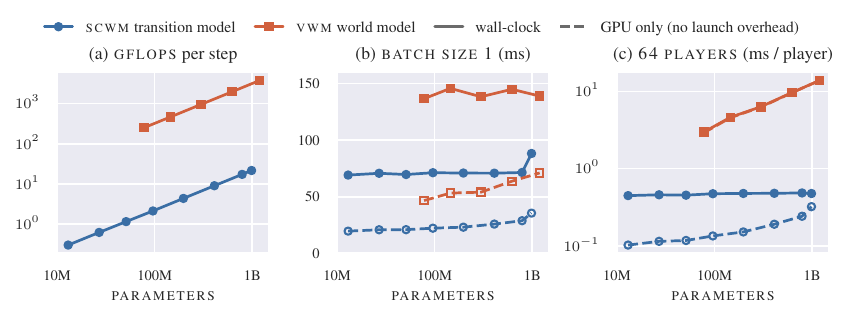}
\vspace{-0.25cm}
\caption{
\textbf{Cost of one step of the dynamics model} (\pwm{} transition model compared to the \vwm{} world model, without renderer or decoder, on a single H100 GPU)
\textbf{(a)} Theoretical compute  measured in FLOPs is about two orders of magnitude lower for the \pwm{} transition model at a similar parameter count. 
\textbf{(b)} Latency at batch size 1, without compilation. The wall-clock time (solid) barely depends on size, because most of it is spent launching GPU kernels. The time the GPU actually computes (dashed) does grow with size.
\textbf{(c)} Cost per step and sample with a batch size of 64: the \vwm{} keeps the GPU busy (solid and dashed line overlap) and its cost grows with size. The \pwm{} transition model is still dominated by kernel launch overhead at this batch size.}
%
%\vspace{-0.45cm}
\label{fig:latency}
\end{figure}

In terms of compute, we compare one step of the \pwm{} transition model and of the \vwm{} world model without decoder (\hCref{fig:latency}), which both model latent dynamics in their respective setup. The \pwm{} transition model needs about two orders of magnitude fewer FLOPs (105--218$\times$) at a similar parameter count, excluding the renderer. At batch size 1, it is  also about 2$\times$ faster in terms of time spent in GPU kernels. 
Memory gains are smaller: The \pwm{} has an overall lower parameter count, but the neural renderer keeps recent frames at full resolution in the history, incurring a memory overhead.  Detailed metrics for every model size at a fixed 12\,s horizon are given in \hCref{tab:pwmcost} (\hCref{app:size}).

A cheap transition model can serve as a fast environment for training agents: 
In \hCref{app:rl}, we test this behavior on a simple policy learning study as preliminary result: With the same 1.5 GPU-hours of policy training, a policy trained inside the 13M transition model matches one trained inside the 983M model in a held-out physics simulator (RocketSim, with a flat arena and open-loop opponents; 43\% vs.\ 41\% success), and the best policy comes from the 197M model of \hCref{tab:mainresults}, while a size-matched \dswm{} does not allow to train a decent policy. Qualitatively, we note that contact dynamics (e.g. modelling a car touching the ball) remains the bottleneck where the world models fall short of an actual game engine. On ViZDoom, we establish a similar result for combat: A 52M model already trains policies as good as models 15$\times$ larger (\hCref{app:vizdoom-rl}).
This cheap transition model also allows higher frame rates which matters for video game experience: With CUDA graphs, one step takes 8.5\,ms, within the 16.7\,ms budget of 60\,fps, and in \hCref{app:framerate} we observe that training at 60fps on synthetic data preserves the state error close to the 10fps model after the first second, at a cost of 1--3 gFID. 

\textbf{Ablation 2: State encoding in \pwm{}.} 
In \hCref{tab:renderer-rope} (left), we ablate the positional embedding of the renderer (\hCref{sec:renderer}): Applying RoPE only to the ego car and the ball tokens brings the most improvement. 
This echoes with the findings of a previous line of work~\citep{xiang2026geometryawarerotarypositionembedding,wu2026rayropeprojectiveraypositional,qiao2026meropemetricrotaryposition} 
 which uses RoPE to encode camera variables: the ego car drives the camera, which always points towards the ball. 

In \hCref{tab:renderer-rope} (right) we also report ablations on teacher vs diffusion forcing, and whether to predict absolute or relative states in the transition model. The results confirm that teacher forcing with relative encoding of states is the best setting for \pwm{}. Intuitively, diffusion forcing also corrupts the past tokens the prediction is conditioned on: Video frames tolerate it better thanks to their redundancy, but state tokens each carry exclusive information.

\label{sec:ablationtransition}
\begin{table*}[tbh]
\centering
\scriptsize
\setlength{\tabcolsep}{3pt}
\resizebox{0.40\linewidth}{!}{%
\centering
\begin{tabular}{lrrrr}
\toprule
Neural renderer & gFID $\downarrow$ & gFDD $\downarrow$ & Drift $\downarrow$ & gPSNR $\uparrow$ \\
\midrule
No RoPE              & 6.39          & 0.241          & 0.062          & 21.10 \\
Ego car             & 6.41          & 0.236          & 0.062          & 21.51 \\
Ego car + ball      & \textbf{6.31} & \textbf{0.232} & \textbf{0.045} & 23.07 \\
All cars + ball      & \textbf{6.31} & 0.234          & \textbf{0.045} & \textbf{23.08} \\
\bottomrule
\end{tabular}
}
\hfill
\resizebox{0.585\linewidth}{!}{%
\centering
\begin{tabular}{lrrr}
\toprule
Transition model & gFID $\downarrow$ & gFVD $\downarrow$ & Ball $\downarrow$ \\
\midrule
TF, delta    & \textbf{9.59} $\pm$ 0.06 & \textbf{89.9} $\pm$ 1.8 & \textbf{2{,}825} $\pm$ 22 \\
TF, absolute & 10.40 $\pm$ 0.49 & 107.1 $\pm$ 7.9 & 3{,}008 $\pm$ 58 \\
DF, absolute & 11.21 $\pm$ 0.37 & 140.3 $\pm$ 4.2 & 3{,}471 $\pm$ 52 \\
\midrule
Ground-truth states & 6.33 $\pm$ 0.02 & 45.4 $\pm$ 0.3 & -- \\
\bottomrule
\end{tabular}}
\caption{
\textbf{State encoding ablations.} On the left, we compare \pwm{} performance when applying RoPE to different game state tokens in the neural renderer (\hCref{sec:scwm}). The car which drives the camera and the ball account for the main gains. %
All three are 197M transition models trained for 50k steps, rendered by the ego car + ball renderer and evaluated with the same protocol (mean $\pm$ std), the TF-delta row is the \pwm{} of \hCref{tab:mainresults}; \textbf{Ball} is the ball position error of the state rollout, and  \textbf{Ground-truth states} refer to the same renderer driven by the recorded states, a floor for the transition model.
}
\label{tab:renderer-rope}
\end{table*}

\textbf{Ablation 3: State encoding in \dswm.}
\label{sec:ablationdswm}
We evaluate alternative ways to encode the game states in \dswm{}.
As described in \hCref{sec:dswm}, our main model uses relative states encoding and RoPE for the positions of the  ego car and the ball, similar to the neural renderer.
The results in \hCref{tab:dswm-state-encoding} show that RoPE helps both encodings, and that the relative encoding gives the best state accuracy, drift and PSNR, at equal or slightly worse gFID and gFVD. 
\begin{table}[tbh]
\centering
\footnotesize
\resizebox{0.95\linewidth}{!}{%
\begin{tabular}{lcrrrrrr}
\toprule
State & Pos.\ RoPE & gFID $\downarrow$ & gFVD $\downarrow$ & DINO drift $\downarrow$ & gPSNR $\uparrow$ & Pos.\ RMSE $\downarrow$ & Ball pos.\ err.\ $\downarrow$ \\
\midrule
Absolute & no  & 11.11 $\pm$ 0.16 & \textbf{97.7} $\pm$ 2.1 & 0.220 & 15.17 & 2178 & 3447 \\
Absolute & yes & \textbf{10.70} $\pm$ 0.05 & 97.8 $\pm$ 0.6 & 0.218 & 15.25 & 2146 & 3322 \\
Relative & no  & 11.27 $\pm$ 0.11 & 102.5 $\pm$ 2.2 & 0.217 & 15.35 & 2113 & 3226 \\
Relative & yes & 11.10 $\pm$ 0.25 & 102.8 $\pm$ 1.2 & \textbf{0.214} & \textbf{15.46} & \textbf{2061} & \textbf{3080} \\
\bottomrule
\end{tabular}
}
\caption{%
\textbf{State encoding designs in  \dswm{}.} Evaluation as in \hCref{tab:mainresults}, mean $\pm$ std.
RoPE helps both encodings; the relative encoding gives the best state accuracy, drift and PSNR, at equal or slightly worse gFID and gFVD.
}
\label{tab:dswm-state-encoding}
\end{table}

\textbf{Ablation 4: GAN-finetuned Decoder.}
\label{sec:decoder}
All results in \hCref{tab:mainresults} leverage the original latent space of the same frozen-encoder codec as MIRA (an RAE with a frozen DINOv3 encoder) and are scored in pixels through its decoder. The decoder was trained with L1, LPIPS and a DINO latent-consistency loss, without an adversarial term.
We further fine-tune the decoder alone, encoder and latents fixed, with L1, LPIPS and an additional hinge GAN loss against a frozen DINOv3-S as discriminator (see \hCref{app:gan-decoder}). We find that this simple finetuning step roughly halves gFID for every model on both datasets and lowers gFVD by about a third on Rocket League and two thirds on ViZDoom. 

\textbf{Ablation 5: How much paired data does the \dswm{} need?}
\label{sec:supervision-study}
Paired video and states are costly to record, whereas gameplay video alone is abundant. We simulate this setting by withholding the states from part of the RoSc training clips, and train \dswm{}s for 100k steps where only a share $X$ of the clips is paired and the rest is video-only (\hCref{app:supervision-study}). With only 10\% of the clips paired, the \dswm{} is within 0.4 gFID of the fully paired model (11.16 vs.\ 10.76) and has the same state error. In contrast, the gFVD keeps improving with more pairs (129.0 vs.\ 108.1). On ViZDoom, with smaller models, 10\% of pairs does not match full pairing (35.2 vs.\ 28.4 gFID). A small ratio of paired data is still necessary: When states and video are only seen on separate clips, training is unstable (16 to 84 gFID depending on $X$). Video-only data can therefore replace most of the paired data, as long as a few pairs tie the two streams together.

\subsection{Measuring and correcting Policy Bias}
\label{sec:controllable}
In the Rocket Science (RoSc) dataset, all cars follow the same policy (Nexto bot). 
As a result, the public MIRA contains notable biases leaking from the policy: For instance, at the start of the game cars often rush towards the ball no matter what action the user inputs.

\begin{figure}[tbh]
\centering
\includegraphics[width=\linewidth]{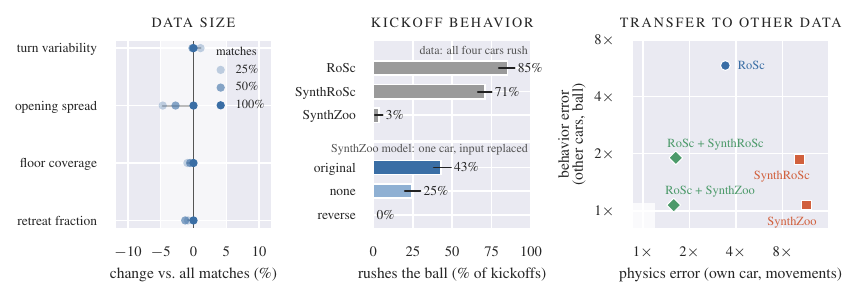}
\vspace{-0.45cm}
\caption{
\textbf{Policy bias lives in the RoSc dataset.}
\emph{Left:} Behavior statistics when training on 25\%, 50\% and 100\% of the RoSc matches barely differ.
\emph{Middle, top:} share of kickoffs in which all four cars rush the ball, in the training data: 85\% in RoSc, 71\% in SynthRoSc, and 3\% in SynthZoo.  \emph{Middle, bottom:} a \pwm{} trained on SynthZoo predicts the 3\,s after a kickoff while the input to a single car is replaced (the other cars keep their original input). With no input, the car still rushes the ball in a quarter of kickoffs; a reverse input stops it completely. 95\% intervals from bootstrap resampling.
\emph{Right:} Five \pwm{}s that differ only in their training data: Rocket Science (RoSc), simulated matches from a policy built to imitate RoSc (SynthRoSc) or from SynthZoo, or a mix. 
Each model is tested on all three sources and compared with the model trained on that single source; Each marker is the model's worst case over the three test sources. RoSc transfers physics, simulated data transfers behavior, and mixing both data sources gets the best of both worlds' performance.}
\label{fig:policy-bias}
\end{figure}

Such biases are much easier to quantify in state space than in pixel space: We measure statistics on state trajectories, e.g.\ how many cars rush the ball at kickoff, how often the ball is hit or how much the steering varies (full list in \hCref{tab:metric-definitions}).
As shown in \hCref{fig:policy-bias} (left), collecting more data from RoSc does not change these statistics as the bias comes from the data content.
The clearest example is the kickoff: in RoSc, all four cars rush the ball in 85\% of kickoffs (\hCref{fig:policy-bias}, middle). Part of it does not even depend on the input, as we verify through a small counterfactual experiment: When one car's actions  are removed after  kickoff in a \pwm{} trained on SynthZoo, it still goes for the ball in 25\% of kickoffs, against 43\% with its own ground-truth actions  (\hCref{fig:policy-bias}, middle).
Since the transition model in \pwm{} is trained on states only, we can augment our initial corpus with synthetic trajectories generated with \rlsynth{} (\hCref{sec:ameleague}).
To analyze the effect of augmented data, we train five \pwm{}s with the same recipe and change only the training data: RoSc trajectories, \rlsynth{}  data using the SynthRoSc policy built to emulate RoSc, \rlsynth{} matches generated from the policy zoo (SynthZoo), and the respective mixtures of RoSc with these two synthetic data. 
Each model is then tested on the three data sources (RoSc, SynthRoSc and SynthZoo) and results are shown in \hCref{fig:policy-bias}, right. 
All three single-source models learn the car physics of their own data equally well, but the main insights are about what biases transfer across policies. 

To measure this, we separate two kinds of prediction accuracy: \emph{Physics} is the motion of the car the model is conditioned on. Since its actions are given, predicting where it goes only requires knowing how the game responds to them. We measure it via the next-frame position error on the ego car; \emph{Behavior} is the motion of the other three cars and the ball, whose actions are not given: Predicting them means guessing what the other players will do, which is precisely where a policy bias may leak. 
For each model, we  measure its prediction error normalized by that of the model trained on the test data (therefore, 1$\times$ means equally good as the model trained on single-source data) and  plot its worst case physics and behavior accuracy over the three test sources.
The model trained on RoSc learns physics that transfers better than when trained on synthetic data.
However, behavior transfers the other way (vertical axis): For instance, the model trained on SynthZoo predicts the other cars and the ball as well as the model trained on each test source, while the model trained on RoSc is up to 5.8$\times$ worse on domains where its policy bias no longer applies.

In other words, the transition model $w_T$ learns the behavior of the policy in its data (policy bias) along with the physics, so changing the data policy changes the behavior $w_T$ predicts.
Finally, mixing RoSc with SynthZoo recovers most of both worlds: It is the only model close to the bottom-left corner, meaning both behavior and physics transfer well (both within 1.1$\times$ of the best model).

A core insight from this experiment is that no access to the game's own engine or code was needed to correct the original RoSc bias: SynthZoo was created from the LLM agent's prior knowledge. As proprietary LLMs are increasingly better at spatial and physics understanding, this opens interesting perspectives on on-demand data generation for world modeling. 
 \hCref{app:novelbehavior} and \hCref{app:mixed-supervision} use the same property to teach the \pwm{} and \dswm{} new \textsc{magnet} and \textsc{hover} actions.%

\begin{figure}[tbh]
  \centering
  \begin{minipage}[t]{0.32\textwidth}
    \centering
    \includegraphics[width=\textwidth]{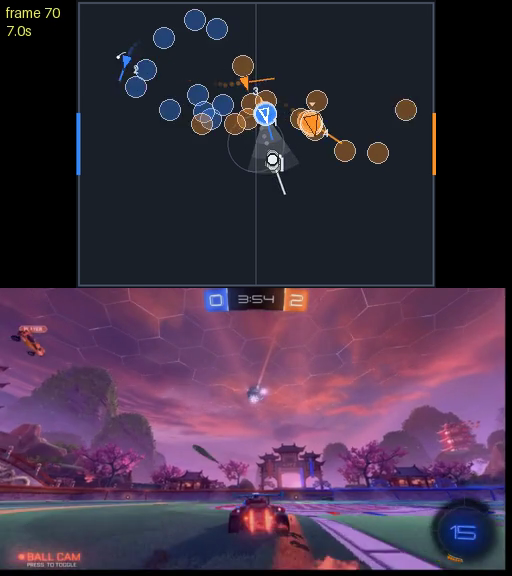}\\
    {\small (a)}
  \end{minipage}\hfill
  \begin{minipage}[t]{0.32\textwidth}
    \centering
    \includegraphics[width=\textwidth]{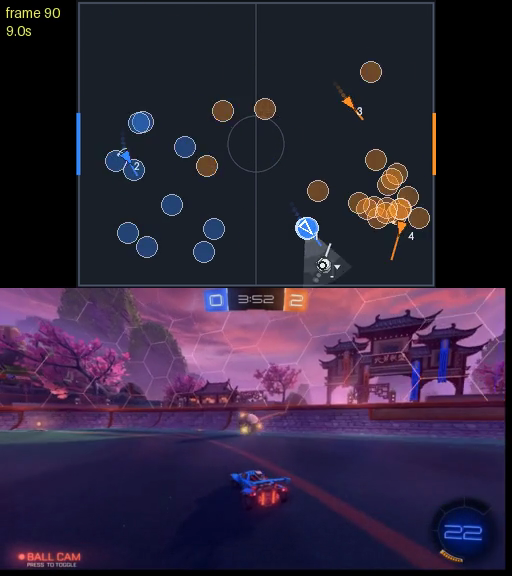}\\
    {\small (b)}
  \end{minipage}\hfill
  \begin{minipage}[t]{0.32\textwidth}
    \centering
    \includegraphics[width=\textwidth]{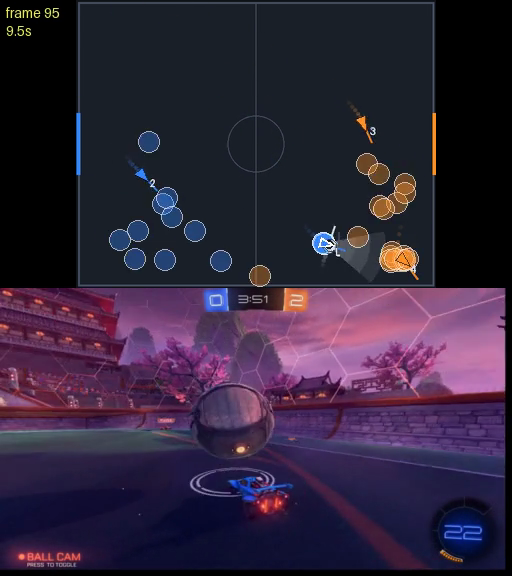}\\
    {\small (c)}
  \end{minipage}
  \vspace{-0.35cm}
  \caption{\label{fig:state-estimation}
  \textbf{\dswm{} is an inverse renderer, mapping  video to states.}
  Here we sample 10 predictions from the state stream to obtain uncertainty estimates. (a) The orange car is visible in the top left of the screen and the sampled estimates  of its position cluster tightly around the ground-truth; (b) After two seconds of the car being out of view, the model correctly identifies the general area  the car is located in, but higher uncertainty; (c) After the car re-enters the view, the prediction tightens again. %
  }
\end{figure}
\subsection{Estimating uncertainty with \dswm}
\label{sec:uncertainty}
In \dswm{}, the flow matching noise $\tau$ is drawn independently for each timestep and each of the modality stream by design,  meaning that for certain frames, denoising the state might be an easier task than denoising the frame or vice versa.
 This makes \dswm{} robust to a missing modality, so it can also train on unpaired data (\hCref{sec:supervision-study}), and enables three inference modes: 
\textbf{(i)} Jointly denoising both the states and video, as in \hCref{fig:arch-details}; \textbf{(ii)} Using the \dswm{} as a neural renderer by teacher-forcing the state and predicting the video; \textbf{(iii)} Using it as a streaming  \textit{inverse} renderer by teacher-forcing the video and predicting the game state.

The latter models uncertainty over hidden information: By sampling several state predictions from one video, we obtain confidence estimates for every state dimension, including the positions of cars the ego car does not see. 
\hCref{fig:state-estimation} illustrates this qualitatively: Position predictions for cars in the ego car's field of view exhibit little variation, clustering tightly around the truth; For off-screen cars, the samples spread out, and they tighten again within a few frames once the car reappears. Measured on 8 held-out clips with 10 samples per frame, using the \dswm{} with absolute state encoding and no anchor (\hCref{app:state-estimation}), the spread is about 35$\times$ wider for cars the camera does not show, but the model is somewhat over-confident: nominal 90\% intervals cover 71--79\% of the true positions. 
\hCref{app:state-estimation} further describes the details of the uncertainty setup.

\vspace{-0.4cm}
\section{Conclusions}

We study how explicit states can be used alongside video to build interactive world models, on the video game Rocket League, with ViZDoom as a second domain.
Decoupling state transitions from rendering makes the dynamics cheap to learn: With the same renderer, shrinking the transition model of a state-centric world model from about 1B to 13--31M parameters barely changes video quality, whereas a video world model degrades below about 600M. Small transition models are also cheap environments for training agents (\hCref{app:rl}). %
Modeling states and video jointly in a dual-stream model instead gives us a natural measure of uncertainty over the parts of the game hidden from the camera, and a dual-stream model can also act as an inverse renderer. It also learns from unpaired data: video-only clips can replace most of the paired data, and synthetic state-only data adds new abilities.
Since the state space is simple and structured, we can leverage an LLM coding agent to  generate novel data which we use to reduce the policy bias with SynthZoo and to teach the model entirely new actions.

\subsection*{Acknowledgements}
This project is funded by Iliad Group, CMA CGM Group and Schmidt Sciences.

\bibliography{iclr2027_conference_v2}
\bibliographystyle{iclr2027_conference}
\clearpage
\appendix
\begingroup
\setlength{\parindent}{0pt}
{\LARGE\sc \papertitle\par}
{\Large Supplementary Material\par}
\endgroup
\section{Rocket Science Dataset}
\label{app:data}

\begin{figure*}[tbh]
\centering
\includegraphics[width=\textwidth]{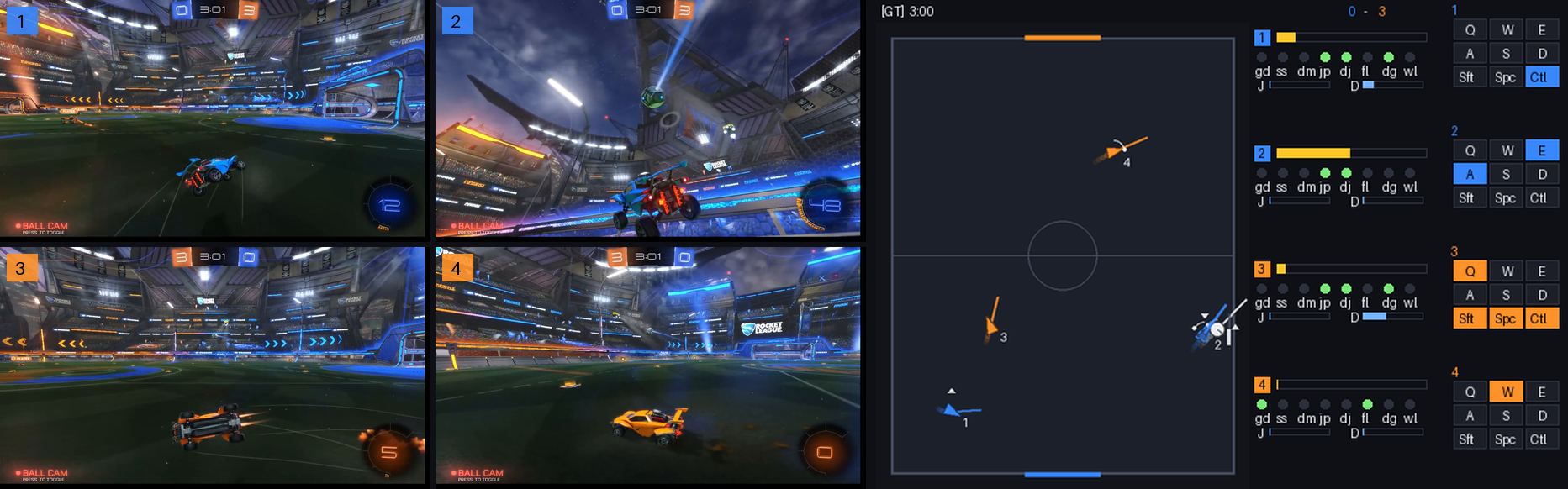}\\[3pt]
\includegraphics[width=\textwidth]{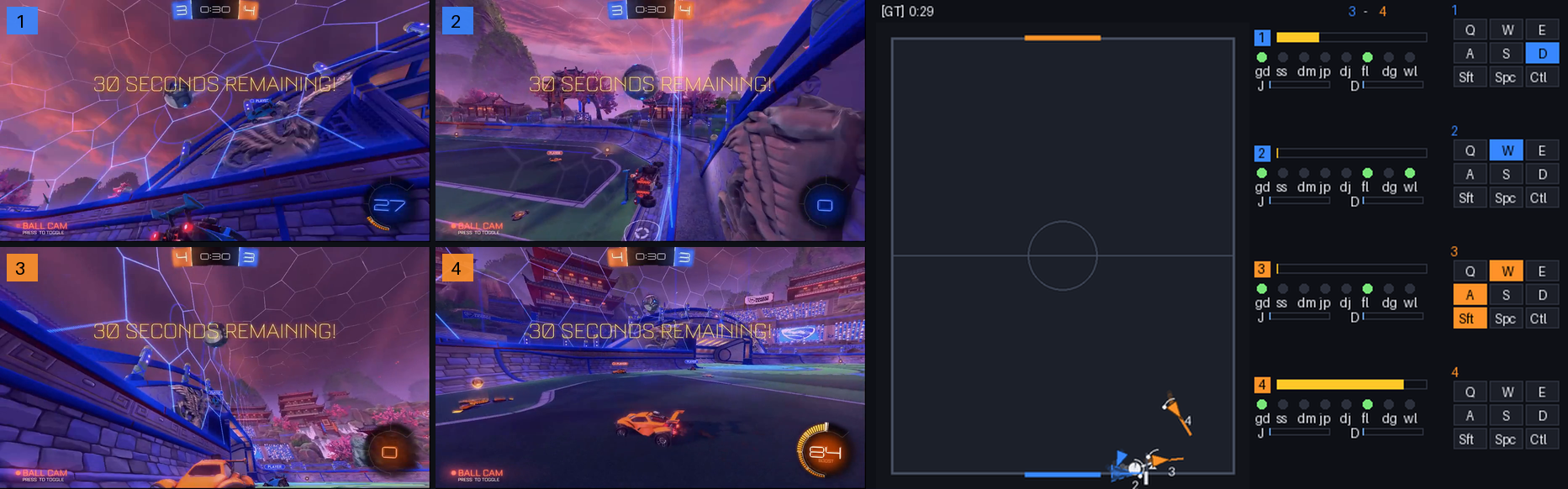}\\[3pt]
\includegraphics[width=\textwidth]{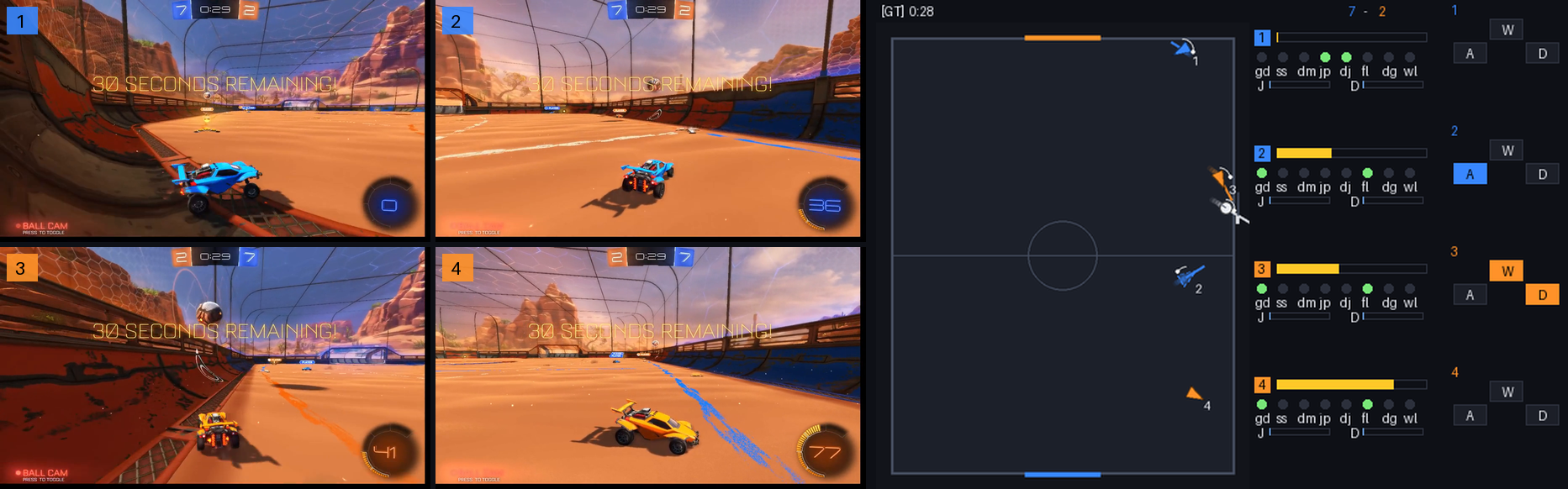}
\caption{%
\textbf{Visualization of the Rocket Science dataset.} Left: The synchronized views of four different players. Right: A visualization of the actions and game states vendored from the public codebase of \cite{mira} and upgraded to include all game states. 
}
\label{fig:dataset-matches}
\end{figure*}

We use the Rocket Science dataset~\citep{mira} as our main data source, a  publicly available dataset for interactive world modeling. It contains a total of 2000 hours of 4-players gameplay recorded at 20 fps, so a total of 8000 hours of single player views divided across roughly 15.8k matches. About 21\% of the frames are goal replays, during which the state stays frozen at the goal while the video shows a replay camera. We remove them from all training and evaluation. 
In addition to the videos, the dataset also contains game states annotations which were not used by the original MIRA model.   Each game state contains 117 dimensions  characterizing:
\begin{itemize}
  \item the global state of the game (4 dimensions): Scores of both teams, time remaining on clock, overtime boolean flag
  \item the ball (13 dimensions): Position (x,y,z coordinates), velocity, angular velocity and rotation as a quaternion
  \item the four cars (25 dimensions per car): Position, velocity, angular velocity, rotation, boost amount, jump timer, dodge timer, team, eight binary flags: on ground, supersonic, is demolished, has jumped, has double jumped, has flip, dodging, on wall
\end{itemize}

Continuous dimensions are trained with mean squared error, discrete ones with binary cross-entropy. In the neural renderer and the \dswm{}, the positions are also encoded with a RoPE variant, described in \hCref{app:rope}. We illustrate a few samples of the dataset in \hCref{fig:dataset-matches}.

\section{Qualitative Samples}
\label{app:qualitative}
As most of our samples are videos, hence do not show adequately on PDF, qualitative samples for all of our experiments throughout the paper and appendix are available on the project page \url{https://kyutai.org/beyondpixels}

\section{Architecture and training details}
\label{app:architecture-details}

\subsection{Flow matching}
Whenever flow matching is mentioned in the main paper, we mean a standard rectified flow objective ~\citep{liu2023rectifiedflow}:
\begin{align}
\mathcal{L}(\theta) =
\mathbb{E}_{\tau \sim U(0,1), \, \varepsilon \sim \mathcal{N}(0, I), z^1 \sim p_{\text{data}}}
\left[ \left\| v_\theta((1 - \tau){\varepsilon} + \tau \cdot {z^1}, \tau) - ({z^1} - \varepsilon) \right\|^2 \right]
\label{eq:flow-matching}
\end{align}
The model learns to predict the instant velocity at the stochastic interpolant between random noise and the normalized target.

\subsection{State Encoding}

\textbf{State normalization.}
For state vectors $s_t$, we pre-compute the elementwise mean $\mu_{abs}$ and standard deviation $\sigma_{abs}$ on the dataset, and then normalize to $\frac{s_t - \mu_{abs}}{\sigma_{abs}}$.
We normalize state differences $s_{t+1} - s_t$ but using pre-computed mean and standard deviation of the \textit{differences} rather than absolute values.

\textbf{\pwm{} (transition model).} The 117-dimensional normalized game state differences are organized into 4 vectors, each containing the normalized differences of a single car state, and a copy of those of the ball and the global states. A shared MLP encoder then projects each of those vectors into the embedding space of the transition model DiT.

\textbf{\pwm{} {neural renderer}.} For the neural renderer, we use a different encoding of the game state than the transition model as we find it to work better in practice. Ablations are available in \hCref{tab:renderer-rope}.
First, visual aspects of the scene not described in the state, such as the arena, are encoded as a single learned token. 
Then, each state is split into 6 groups: one for global game information (e.g. time, score), one for the ball, and one for each of the four cars. Each is embedded as a single token via a linear layer. The four cars share the same linear weights and are told apart by a learned per-slot embedding. An additional learned embedding marks the ego car.

\textbf{Dual-stream world model.}
For the \dswm{}, we pass the state differences $s_{t} - s_{t - 1}$ through a simple module that converts it into 7 tokens: four for the cars, one for the ball, and two for global information.
The state is noised at its own noise level, different from the video noise level.  Nonetheless, both noise levels (state and video) are embedded into every state token so that each stream knows how much to trust the other, and that the previous clean state can be given as an extra input (the anchor). Finally,  the state stream is also narrower than the video stream (512 vs.\ 1600 channels).

\subsection{Details on RoPE in the neural renderer}
\label{app:rope}

\textit{3D positional encoding.} To let the latent tokens read positions directly, we rotate the key vector of each state token according to the 3D world position $p=(p_x,p_y,p_z)$ of its entity, and leave the queries of the latent tokens unrotated, which is equivalent to a $(0,0,0)$ position in the 3D world.
Unlike standard RoPE~\citep{su2024roformer}, which rotates by an angle given by the discrete position of a token in a sequence, we split each key into three parts that are rotated independently by the continuous $x$, $y$ and $z$ coordinates, each over the same log-spaced range of frequencies:
\begin{align}
    \tilde{k} =
    \begin{bmatrix}
        \tilde{k}_x \\ \tilde{k}_y \\ \tilde{k}_z
    \end{bmatrix} =
    \begin{bmatrix}
        R_{\theta}(p_x) & 0 & 0 \\
        0 & R_{\theta}(p_y) & 0 \\
        0 & 0 & R_{\theta}(p_z)
    \end{bmatrix}
    \begin{bmatrix}
        k_x \\ k_y \\ k_z
    \end{bmatrix}
\end{align}
where $R_\theta(\cdot)$ is the standard RoPE rotation and coordinates are normalized by the arena size. Tokens without a position (game and arena) are not rotated.

\subsection{Training hyperparameters}
\label{app:hyperparameters}
\hCref{tab:hyperparameters} lists the main training settings of the models of \hCref{tab:mainresults} in the main paper, and of the self-forcing fine-tunes of \hCref{tab:self-forcing}.

\begin{table}[tbh]
\centering
\footnotesize
\resizebox{\linewidth}{!}{%
\begin{tabular}{ll}
\toprule
Model & Settings \\
\midrule
\vwm{} & AdamW, lr $10^{-4}$, $\beta=(0.9, 0.99)$, weight decay 0.1, batch 48, 250k steps, 1k warmup steps, EMA 0.9999 \\
\pwm{} transition model & Muon, lr $1.5\times10^{-4}$, batch 2{,}304, 50k steps: 500 warmup, 39.5k constant, 10k decay \\
\pwm{} neural renderer & width 1536, depth 16, batch 48, 250k steps \\
\dswm{} & video stream width 1600, depth 16, state stream width 512, batch 48, 250k steps \\
Self-forcing, context & $k=8$, 10k steps, applied with probability 0.5, lr $0.3\times$ that of the parent \\
Self-forcing, distribution matching & $k=8$, 6k iterations, generator lr $2\times10^{-6}$, score model lr $4\times10^{-7}$, 5 score updates per generator step \\
\bottomrule
\end{tabular}}
\caption{\textbf{Training hyperparameters} used to train the different models in the main setting, as well as additional self-forcing experiments.}
\label{tab:hyperparameters}
\end{table}

\section{Ablation on \pwm{} model size}
\label{app:size}
\textbf{Model size.} \hCref{tab:pwmcost} complements \hCref{fig:pwmsize} with detailed metrics at a fixed 12\,s horizon: the smallest \pwm{} (31M) is already as good as a \vwm{} of about 618M parameters. \hCref{tab:pwmcost-current} repeats the \pwm{} ladder with the renderer and protocol of \hCref{tab:mainresults} and leads to the same conclusion: video quality barely depends on the size of the transition model, while the state error improves slightly up to about 200M parameters. The two setups differ, so the same width does not give the same parameter count. These transition models are also used as environments in the agent experiments of \hCref{app:rl}.

\textbf{Self-forcing.} \hCref{tab:sf-trained-through} reports \pwm{} performance after self-forcing. Every model drifts from the true state trajectory during rollout, because it trains on true previous states and serves on its own predictions. Self-forcing fine-tunes a finished model on its own rollouts (the last $k$ frames of each training window), so that it learns from its own mistakes. On the small transition models of \hCref{tab:sf-trained-through}, it more than halves the state drift and makes the model follow its actions almost perfectly. The gain is mostly in-domain: on recorded clips, the drift barely changes. A short unroll ($k{=}8$) recovers most of the drift but loses on gFID.

\begin{table}[tbh]
\centering
\small
\setlength{\tabcolsep}{5pt}
\resizebox{0.85\linewidth}{!}{%
\begin{tabular}{lrrrrr}
\toprule
& \multicolumn{4}{c}{Video quality} & State \\
\cmidrule(lr){2-5}\cmidrule(lr){6-6}
Model & gFID $\downarrow$ & gFDD $\downarrow$ & gPSNR $\uparrow$ & DINO drift $\downarrow$ & $\ell_2$ drift $\downarrow$ \\
\midrule
GT-state trajectory (floor) & 5.64 & 0.217 & 21.98 & 0.051 & --- \\
\midrule
\multicolumn{6}{l}{\emph{State-centric world model (\pwm)}} \\
\quad 256w  & 10.53 & 0.606 & 14.99 & 0.215 & 0.156 \\
\quad 384w  & 10.59 & 0.590 & 15.01 & \textbf{0.213} & 0.156 \\
\quad 512w  & \textbf{10.13} & \textbf{0.575} & 15.00 & 0.215 & 0.155 \\
\quad 704w  & 10.34 & 0.604 & \textbf{15.06} & 0.214 & \textbf{0.154} \\
\quad 1024w & 10.33 & 0.600 & 15.05 & 0.214 & \textbf{0.154} \\
\quad 1472w & 10.30 & 0.599 & 15.03 & 0.214 & 0.155 \\
\midrule
\multicolumn{6}{l}{\emph{Video world model (\vwm)}} \\
\quad 512w  & 17.37 & 0.929 & 14.53 & 0.238 & --- \\
\quad 704w  & 14.27 & 0.814 & 14.60 & 0.233 & --- \\
\quad 1024w & 12.30 & 0.676 & 14.59 & 0.233 & --- \\
\quad 1472w & 10.54 & 0.644 & 14.55 & 0.230 & --- \\
\quad 2048w & 10.62 & 0.644 & 14.66 & 0.226 & --- \\
\bottomrule
\end{tabular}
}
\caption{%
\textbf{Performance of \pwm{} and \vwm{} at different model width for a fixed 12\,s horizon} (240-frame rollouts).
A 31M \pwm{} reaches pooled gFID 10.53, while the \vwm{} needs about 618M to reach the same performance.  Best world model in bold (the first row, rendered from ground-truth states, is a floor). %
Both ladders use a different renderer and evaluation setup than \hCref{tab:mainresults} (ground-truth floor 5.64), so absolute values are not comparable with \hCref{tab:mainresults}. \hCref{tab:pwmcost-current} repeats the \pwm{} ladder with the setup of \hCref{tab:mainresults}.}
\label{tab:pwmcost}
\end{table}
\begin{table}[tbh]
\centering
\small
\resizebox{0.85\linewidth}{!}{%
\begin{tabular}{lrrrrrr}
\toprule
Model & Params & gFID $\downarrow$ & gFDD $\downarrow$ & gPSNR $\uparrow$ & DINO drift $\downarrow$ & Pos.\ RMSE $\downarrow$ \\
\midrule
GT-state trajectory (floor) & -- & 6.34 & 0.236 & 23.14 & 0.045 & -- \\
\midrule
\quad 256w  & 12.9M & 9.50 & 0.477 & 15.12 & 0.223 & 2{,}131 \\
\quad 384w  & 27.4M & 9.51 & \textbf{0.432} & 15.23 & 0.220 & 2{,}078 \\
\quad 512w  & 51.4M & \textbf{9.43} & 0.478 & 15.34 & 0.217 & 2{,}036 \\
\quad 704w  & 95.6M & 9.71 & 0.508 & \textbf{15.41} & \textbf{0.214} & 2{,}017 \\
\quad 1024w (\hCref{tab:mainresults}) & 197M & 9.69 & 0.523 & 15.37 & \textbf{0.214} & \textbf{1{,}982} \\
\quad 1472w & 409M & 10.85 & 0.618 & 15.06 & 0.220 & 2{,}079 \\
\quad 2048w & 787M & 9.79 & 0.508 & 15.20 & 0.217 & 2{,}015 \\
\quad 2304w & 983M & 10.33 & 0.554 & 15.23 & 0.217 & 2{,}034 \\
\bottomrule
\end{tabular}}
\caption{%
\textbf{\pwm{} size ladder with the setup of \hCref{tab:mainresults}.} Transition models of 13M to 983M parameters, rendered by the renderer of \hCref{tab:mainresults} and evaluated with its protocol over a 12\,s horizon (the 1472w run looks like an outlier). As in \hCref{tab:pwmcost}, video quality is flat in size from 13M parameters up, while the state error improves slightly up to about 200M. These transition models are also the environments of \hCref{app:rl}. 
}
\label{tab:pwmcost-current}
\end{table}

\begin{table}[tbh]
\centering
\small
\setlength{\tabcolsep}{5pt}
\begin{tabular}{lrrrrr}
\toprule
& \multicolumn{2}{c}{State error $\downarrow$} & Action & \multicolumn{2}{c}{gFID $\downarrow$} \\
\cmidrule(lr){2-3}\cmidrule(lr){5-6}
Model & simulated & recorded & following $\uparrow$ & pooled & at 12\,s \\
\midrule
\pwm{} 231M                       & 0.1517 & 0.207 & 0.867 & 13.98 & 34.8 \\
\quad + self-forcing ($k{=}8$)  & 0.0720 & 0.202 & \textbf{0.992} & 14.78 & 33.4 \\
\quad + self-forcing ($k{=}20$) & \textbf{0.0546} & \textbf{0.198} & \textbf{0.992} & \textbf{13.43} & \textbf{30.5} \\
\midrule
\pwm{} 93M                        & 0.1509 &       & 0.898 & 14.71 & \\
\quad + self-forcing ($k{=}20$) & \textbf{0.0620} &       & \textbf{1.000} & \textbf{13.64} & \\
\bottomrule
\end{tabular}
\caption{%
\textbf{Self-forcing closes part of the gap to the ground-truth trajectory.} Best result per model size in bold. Transition models of 231M and 93M parameters, fine-tuned for 20k steps. State error is the rollout $\ell_2$ drift on held-out simulated or recorded clips, and gFID is the in-training metric, not the protocol of \hCref{tab:mainresults}.
}
\label{tab:sf-trained-through}%
\end{table}

\section{GAN-fine-tuned decoder}
\label{app:gan-decoder}
All our video models generate in the latent space of the same codec as MIRA, an RAE with a frozen DINOv3 encoder, and are scored in pixels through its decoder. This decoder was trained with L1, LPIPS and a DINO latent-consistency loss, without an adversarial term, so it tends to blur the details it is uncertain about. Two observations point to the decoder as a bottleneck: when each frame is predicted from the real past, both the \vwm{} and the renderer on ground-truth states already score at the codec's own reconstruction floor (about 5.9 gFID), and changing the sampler settings moves gFID very little (\hCref{app:robustness}).

\textbf{Setup.} We fine-tune the decoder alone, keeping the encoder, and therefore the latents, fixed. The loss combines L1, LPIPS and a hinge GAN loss. The discriminator is a frozen DINOv3-S backbone with trainable heads, and we apply DiffAugment to its inputs. We also add Gaussian noise (standard deviation up to 0.5) to the input latents, so that the decoder learns to map slightly off-manifold latents, such as those produced by the world models, to clean frames. Fine-tuning takes 6k steps (about 2 hours on 8 GPUs) on Rocket League and 4k steps on ViZDoom. The world models themselves are not changed: their latents are simply decoded with the new decoder. The discriminator saturates early in training, so we do not attribute the gain to the adversarial term alone, and the final checkpoint was chosen on the test clips.

\begin{table}[tbh]
\centering
\footnotesize
\begin{tabular}{llcccc}
\toprule
& & \multicolumn{2}{c}{Original decoder} & \multicolumn{2}{c}{GAN decoder} \\
\cmidrule(lr){3-4}\cmidrule(lr){5-6}
& & gFID $\downarrow$ & gFVD $\downarrow$ & gFID $\downarrow$ & gFVD $\downarrow$ \\
\midrule
\multirow{5}{*}{Rocket League}
& Codec floor             & 5.87             & 30.3  & \textbf{0.63}             & \textbf{5.5} \\
& Renderer on true states & 6.33 $\pm$ 0.02  & 45.4  & \textbf{1.05} $\pm$ 0.00  & \textbf{15.8} \\
& \pwm{}                  & 9.62 $\pm$ 0.30  & 86.5  & \textbf{4.70} $\pm$ 0.16  & \textbf{54.7} \\
& \vwm{}$^\dagger$        & 10.43 $\pm$ 0.15 & 104.3 & \textbf{5.69} $\pm$ 0.06  & \textbf{69.9} \\
& \dswm{}                 & 11.10 $\pm$ 0.25 & 102.8 & \textbf{6.32} $\pm$ 0.39  & \textbf{70.5} \\
\midrule
\multirow{5}{*}{ViZDoom}
& Codec floor             & 8.99             & 100.7 & \textbf{1.68}             & \textbf{6.2} \\
& Renderer on true states & 12.84 $\pm$ 0.05 & 132.0 & \textbf{4.21} $\pm$ 0.07  & \textbf{28.8} \\
& \pwm{}                  & 15.60 $\pm$ 0.04 & 149.1 & \textbf{7.38} $\pm$ 0.07  & \textbf{44.8} \\
& \vwm{}                  & 16.34 $\pm$ 0.33 & 158.8 & \textbf{7.86} $\pm$ 0.15  & \textbf{52.3} \\
& \dswm{}                 & 14.95 $\pm$ 0.16 & 151.3 & \textbf{6.58} $\pm$ 0.15  & \textbf{43.2} \\
\bottomrule
\end{tabular}

\caption{\textbf{Original vs.\ GAN-fine-tuned decoder}, protocol of \hCref{tab:mainresults} (mean $\pm$ std of gFID, the codec floor being deterministic). The world models are unchanged. Only the decoder differs. Bold: the better decoder. Codec floor: each frame decoded from its 16 most recent latents, as for the models (whole-clip decode: 5.43 / 32.3 on Rocket League with the original decoder, 8.65 / 102.7 and 1.66 / 6.8 on ViZDoom). ViZDoom: the models of \hCref{tab:vizdoom-main}, with state re-noise 0.3 for the \dswm{}. $^\dagger$A single \vwm{} training run.}
\label{tab:decoder}
\end{table}

\textbf{Results.} The fine-tuned decoder roughly halves gFID for every model on both datasets, and lowers gFVD by about a third on Rocket League and two thirds on ViZDoom (\hCref{tab:decoder}). It costs little gPSNR and leaves DINO drift and state errors unchanged, while the same fine-tune without the adversarial term barely helps. The remaining gap to the codec floor grows with the rollout horizon, so it comes from the drift of the world models rather than from the decoder. The ranking of the models barely changes: on Rocket League the \pwm{} stays best on both metrics. On ViZDoom the \dswm{} stays best on gFID, while the \dswm{} and the \pwm{}, within noise of each other on gFVD, swap places.

\textbf{Protocol effects.} Absolute video scores also depend on the evaluation protocol: even two halves of the real test frames score about 5 gFID against each other. With 240 strongly correlated test clips, finite-sample bias accounts for roughly 2 gFID points, so differences below about 0.5 gFID should not be over-read.

\section{Robustness of the main comparison}
\label{app:robustness}
\textbf{Variants of the \dswm{}.} To check that the gap between the \dswm{} and the \pwm{} in \hCref{tab:mainresults} is not due to the \dswm{} recipe or its size, we train several variants of it (\hCref{tab:dswm-variants}): with noise on the previous state that each state token carries, so that it learns to cope with its own imperfect states, trained on all three inference modes, with both changes, and resized to the parameter count of the \pwm{}. None of these changes closes the gap. Three training runs of the \vwm{} differ by up to about 10 gFVD but barely in gFID: gFVD differences of that size between models should be read with care, whereas gFID is stable.

\begin{table}[tbh]
\centering
\footnotesize
\setlength{\tabcolsep}{4pt}
\resizebox{\linewidth}{!}{%
\begin{tabular}{l r rrrr}
\toprule
Model & Params & gFID $\downarrow$ & gFVD $\downarrow$ & Pos.\ RMSE $\downarrow$ & Ball pos.\ err.\ $\downarrow$ \\
\midrule
\dswm{}                                     & 1.19B  & 11.10 $\pm$ 0.25 & 102.8 $\pm$ 1.2 & 2{,}061 $\pm$ 11 & 3{,}080 $\pm$ 23 \\
\quad + anchor noise $\sigma{=}0.05$        & 1.19B  & 10.91 $\pm$ 0.21 & 100.9 $\pm$ 0.8 & 2{,}066 $\pm$ 18 & 3{,}122 $\pm$ 16 \\
\quad + anchor noise $\sigma{=}0.2$         & 1.19B  & 10.66 $\pm$ 0.10 & 101.4 $\pm$ 4.0 & 2{,}083 $\pm$ 42 & 3{,}150 $\pm$ 111 \\
\quad + all modes                           & 1.19B  & 11.12 $\pm$ 0.19 & 103.4 $\pm$ 4.7 & 2{,}168 $\pm$ 13 & 3{,}358 $\pm$ 35 \\
\quad + both ($\sigma{=}0.05$)              & 1.19B  & 11.25 $\pm$ 0.17 & 97.1 $\pm$ 3.5 & 2{,}174 $\pm$ 28 & 3{,}354 $\pm$ 77 \\
\quad + both ($\sigma{=}0.2$)               & 1.19B  & 11.21 $\pm$ 0.17 & 96.7 $\pm$ 3.8 & 2{,}194 $\pm$ 19 & 3{,}409 $\pm$ 14 \\
\quad + both ($\sigma{=}0.05$), size-matched & 1.158B & 10.79 $\pm$ 0.17 & 95.2 $\pm$ 3.0 & 2{,}133 $\pm$ 9  & 3{,}267 $\pm$ 31 \\
\midrule
\pwm{}                                      & 1.157B & \textbf{9.62 $\pm$ 0.30} & \textbf{86.5 $\pm$ 2.0} & \textbf{1{,}957 $\pm$ 32} & \textbf{2{,}808 $\pm$ 67} \\
\midrule
\vwm{}, run 1                               & 1.2B   & 10.34 $\pm$ 0.15 & 98.5 $\pm$ 4.3  & -- & -- \\
\vwm{}, run 2                               & 1.2B   & 10.51 $\pm$ 0.26 & 109.1 $\pm$ 3.2 & -- & -- \\
\vwm{}, run 3                               & 1.2B   & 10.20 $\pm$ 0.30 & 100.5 $\pm$ 3.4 & -- & -- \\
\vwm{}, across runs                         & 1.2B   & 10.35 $\pm$ 0.16 & 102.7 $\pm$ 5.7 & -- & -- \\
\bottomrule
\end{tabular}}
\caption{%
\textbf{\dswm{} variants and \vwm{} training runs.} Evaluation as in \hCref{tab:mainresults}, mean $\pm$ std (last row: across the three runs). Anchor noise: noise of standard deviation up to $\sigma$ on the previous state each state token carries. All modes: training on rendering, reading and joint generation instead of joint generation only. Size-matched: streams resized to the parameter count of the \pwm{}.
}
\label{tab:dswm-variants}
\end{table}

\textbf{Self-forcing across model types.} We fine-tune each model on its own rollouts with two self-forcing methods (\hCref{tab:self-forcing}). \emph{Context} self-forcing replaces part of the history with the model's own rollout and keeps the recorded frames as targets. \emph{Distribution matching}, following Self Forcing, matches the distribution of the frozen parent without recorded targets. Context self-forcing helps the \pwm{}, hurts the video coherence of the \dswm{} and makes the \vwm{} collapse: once the video has drifted, the recorded targets no longer match it, and the model learns to jump back to them. Distribution matching avoids this and keeps or improves all three models, the \vwm{} most (9.68 gFID, 83.5 gFVD). Drift in pixels is therefore much harder to correct with recorded targets than drift in states.

\begin{table}[tbh]
\centering
\footnotesize
\begin{tabular}{ll rr}
\toprule
Model & Fine-tuning & gFID $\downarrow$ & gFVD $\downarrow$ \\
\midrule
\multirow{3}{*}{\pwm{}} & none (parent) & 9.62 $\pm$ 0.30 & 86.5 $\pm$ 2.0 \\
 & context        & \textbf{9.01} $\pm$ 0.09 & \textbf{84.0} $\pm$ 2.4 \\
 & distribution matching & 9.23 $\pm$ 0.23 & 84.8 $\pm$ 1.8 \\
\midrule
\multirow{3}{*}{\dswm{} (size-matched)} & none (parent) & 10.79 $\pm$ 0.17 & 95.2 $\pm$ 3.0 \\
 & context        & 10.70 $\pm$ 0.22 & 120.0 $\pm$ 1.2 \\
 & distribution matching & 10.77 $\pm$ 0.18 & 94.4 $\pm$ 3.5 \\
\midrule
\multirow{3}{*}{\vwm{} (run 1)} & none (parent) & 10.30 $\pm$ 0.25 & 98.1 $\pm$ 5.3 \\
 & context        & 20.20 $\pm$ 0.25 & 417.8 $\pm$ 1.9 \\
 & distribution matching & \textbf{9.68} $\pm$ 0.14 & \textbf{83.5} $\pm$ 2.0 \\
\bottomrule
\end{tabular}
\caption{%
\textbf{Self-forcing methods across model types.} Context: recorded frames as targets after a self-generated history. Distribution matching: matches the frozen parent, without recorded targets. Evaluation as in \hCref{tab:mainresults}, mean $\pm$ std.
}
\label{tab:self-forcing}
\end{table}

\textbf{Sampler settings.} All models use 10 denoising steps, and the renderer of the \pwm{}, although trained with condition dropout, is sampled without guidance unless stated otherwise. Varying one sampler setting at a time (steps, guidance, temperature, schedule shift, EMA, re-noising of past frames) does not change the comparison. More denoising steps help every model, the \vwm{} most, but the \pwm{} stays ahead at the same setting. Guidance improves the gFVD of the \pwm{} to 80.2 at scale 3 without changing its gFID. The other settings change gFID very little or make it worse.

\section{Building \rlsynth{}}
\label{app:ameleague}
\subsection{Building \rlsynth{} with an LLM coding agent}
\label{app:rlsynth-building}
\rlsynth{} was written in pure Python by prompting an LLM, alternating data analysis, fitting and verification against the recordings. 

The Rocket Science training dataset contains known policy bias as it was collected fully from matches of bots using the identical policy playing against one another (see \hCref{sec:controllable}  and \cite{mira}). Prompting an LLM to analyze a subset of the Rocket Science data already brings game knowledge beyond the data: demolitions never appear in 624k sampled car-frames, since a random 4s clip almost never contains one, yet \rlsynth{} models them correctly from the LLM's prior knowledge of the game. 

\textbf{Fitting and priors.} Physics constants that could be measured by the agent from short clips were fitted to the trajectories in Rocket Science (e.g.\ gravity $-649.4$\,uu\,s$^{-2}$, ball drag $-0.0309$\,s$^{-1}$, bounce restitution 0.575, boost drain 0.34 tank\,s$^{-1}$ fitted, 0.318 effective). Other constants, such as the arena size or speed caps, were set by the LLM agent from its prior game knowledge.

\textbf{Verification.} After every change, the engine was checked against real data in two ways: replaying real ball flights from their first frame, which revealed that the first engine had no air drag (62\,uu off after 1.5\,s), and comparing whole generated matches with real ones, both on statistics and on events that must happen (e.g.\ the ball never stays still next to a car). Several bugs passed these checks and were caught by one of the authors watching rendered matches, for instance cars leaving the octagonal arena or a left-turn action recorded as a right turn.

\textbf{Calibration.} The SynthRoSc player profile was tuned trait by trait against held-out recordings. Most traits land within 5\% (e.g.\ idle time 8.2\% vs.\ 8.2\%, cars rushing the kickoff 3.5 vs.\ 3.7 of 4), while boost use and airborne time stay too low because of missing physics.

\subsection{How \rlsynth{} works, and comparison to RocketSim engine }
\label{app:rlsynth-engine}
A match is configured by the fitted physics, four player profiles (103 behavior parameters, e.g.\ kickoff commitment, turning or boost use) and a team assignment. The ball has gravity, drag, bounces and spin, and the engine models car--ball impulses, demolitions, boost pads, match phases, jumps, dodges and aerials. The car, however, is a point whose heading follows its velocity: It cannot drift and does not drive on walls. 
Actions are not inputs but are read off the motion each tick produced, using the vocabulary of 19 binary actions from Rocket Science, augmented with two new actions (\textsc{magnet} and \textsc{hover}) for the two new abilities introduced in \hCref{app:novelbehavior}. These two are specified as short plug-in rules (e.g.\ \textsc{magnet} pulls the ball toward the car for 1s). A 5-minute match takes about 1.4s to be generated on one CPU core.

We use RocketSim as reference, the open-source reimplementation of the game physics in which the Nexto bots were trained, which we run without game assets (\hCref{tab:rlsynth-rocketsim}). The ball's free flight is essentially identical in both engines (0.4\,uu apart after 1\,s at the same tick rate), but contacts differ (\rlsynth{} chips the ball too high), and RocketSim's car matches the recordings far better: \rlsynth{} reaches 2{,}199\,uu\,s$^{-1}$ without boost instead of about 1{,}410. In exchange, \rlsynth{} is much easier to extend, e.g. adding a new ability only requires minimal editing.

\begin{table}[tbh]
\centering
\small
\setlength{\tabcolsep}{5pt}
\begin{tabular}{llll}
\toprule
Quantity & RoSc (measured) & RocketSim & \rlsynth{} \\
\midrule
\multicolumn{4}{l}{\emph{Ball}} \\
\quad gravity (uu\,s$^{-2}$)            & $-649.0$ & $-650.0$ & $\mathbf{-649.4}$ \\
\quad air drag (s$^{-1}$)                & $-0.0310$ & $-0.0300$ & $\mathbf{-0.0309}$ \\
\quad floor restitution                  & 0.606 & \textbf{0.600} & 0.575 \\
\quad wall restitution                   & 0.600 & \textbf{0.600} & 0.582 \\
\midrule
\multicolumn{4}{l}{\emph{Car}} \\
\quad boost acceleration (uu\,s$^{-2}$)  & 991 & \textbf{992} & 1920 \\
\quad top speed without boost (uu\,s$^{-1}$) & $\approx$1410 & \textbf{1410} & 2199 \\
\quad jump vertical speed (uu\,s$^{-1}$) & 316 & \textbf{310--357} & 518 \\
\quad boost drain (tank\,s$^{-1}$)       & 0.333 & \textbf{0.333} & 0.318 \\
\bottomrule
\end{tabular}
\caption{%
\textbf{\rlsynth{} and RocketSim against the real game.} Physical constants measured on the Rocket Science
recordings (46.5\,h of play), compared with the open-source RocketSim engine and with \rlsynth{}.
\rlsynth{} matches the ball's free flight (the constants it was fitted to), while its car is not a physical model.
Bold: closer to the measured value.
}
\label{tab:rlsynth-rocketsim}
\end{table}

\subsection{SynthZoo Generation}
\label{app:rlsynth-zoo}
SynthZoo randomly samples 35 strategy parameters for every car at every match (kickoff commitment, ball chasing, turning, aim errors, reaction delay, boost use, rotation, \dots): Each player is unique. Some of the policy biases from Rocket Science were so consistent that the LLM agent first hardcoded them in the engine, so \rlsynth{} adds seven parameters for these habits, e.g.\ steering flicker, never coasting, and refusing to boost with a low tank.

\subsection{Using \rlsynth{} as a world model}
\label{app:rlsynth-wm}
A natural question that may arise is why learn a transition model $w_T$ when \rlsynth{} already emulates the game. 
First, \rlsynth{} is not interactive, it does not take actions as inputs but rather generates a trajectory of states. 
To palliate this, we prompt the coding agent to write an action-to-motion decoder using the engine's own constants. This allows us to use \rlsynth{} as a transition model and to compare with the learned $w_T$ in \pwm{}. 
 On a set of 384 Rocket Science test clips of 30s, the state error of the 231M parameters \pwm{} is 14\% lower than that of the engine (0.195 vs.\ 0.228). More fundamentally, the \rlsynth{} engine needed an action interface before the question could even be asked, and its abilities were written by hand, whereas the \pwm{} learns them from trajectories directly. Furthermore as shown in \hCref{sec:controllable}, mixing real data with synthetic trajectories can further boost performance, and this data mixture setup is only possible with the learned transition model. 

\section{Novel Behavior Synthesis through the State Space}

\subsection{Novel Action Synthesis in \pwm{}}
\label{app:novelbehavior}
As introduced in \hCref{sec:ameleague}, we can further exploit the state space to create entirely new actions synthetically.
Specifically, we prompt the LLM coding agent that built \rlsynth{} (\hCref{app:rlsynth-building}) to introduce two new actions as short rule-based behaviors: \textsc{magnet} lets a player pull the ball towards themselves for one second and \textsc{hover} lets a player fly at a fixed altitude for a few seconds. We then generate matches with \rlsynth{} in which two of the four cars can use the new action, and use them to train a \pwm. 

We also generate a held-out set for benchmarking: To test whether a trained \pwm{} is able to model the new actions, we first evaluate how much a rollout generated by the model differs from a ground-truth trajectory given the same input actions.
In addition, we run a counterfactual evaluation on the same data: Given a rollout, we delete one of the novel \textsc{magnet}/\textsc{hover} actions and measure how much the rollout changes after regenerating it: If the difference is low, this means the model was not actually responding to the given action but rather treating them as ambient dynamics. 
Results are reported in \hCref{tab:ability}: The \pwm{} is able to model the new actions, and the counterfactual evaluation shows that the model is indeed responding to the new actions. Qualitative samples are given in \hCref{app:qualitative}.
Increasing the \pwm's parameter count marginally improves performance on modeling the new actions, but a more sizeable improvement comes from self-forcing, i.e., training the model on its own rollouts. 
The most interesting insight from this experiment is that no access to the game's own engine or code was needed: the two actions were written as short rules (74--134 lines each) by an LLM coding agent, and the \pwm{} learns them from the generated trajectories alone. As LLMs keep improving at spatial and physics understanding, this opens interesting perspectives on on-demand data generation for action modeling.

\begin{table}[tbh]
\centering
\small
\setlength{\tabcolsep}{5pt}
\begin{tabular}{lrrr}
\toprule
& \multicolumn{2}{c}{Prediction error (uu) $\downarrow$} & Error increase when \\
\cmidrule(lr){2-3}
Model & action used & action not used & the action is deleted $\uparrow$ \\
\midrule
\multicolumn{4}{l}{\emph{\textsc{magnet}: error on the ball's position}} \\
\quad trained without \textsc{magnet}, 231M & 426.7 & 233.5 & $0\%$ \\
\addlinespace[2pt]
\quad trained with \textsc{magnet}, 31M  & 300.2 & 225.2 & $31\%$ \\
\quad trained with \textsc{magnet}, 93M  & 287.6 & 218.8 & $37\%$ \\
\quad trained with \textsc{magnet}, 231M & 288.3 & 218.3 & $36\%$ \\
\quad trained with \textsc{magnet}, 993M & 283.0 & 213.6 & $39\%$ \\
\addlinespace[2pt]
\quad \quad + self-forcing, 93M  & 175.6 & 129.7 & $97\%$ \\
\quad \quad + self-forcing, 231M & \textbf{165.2} & \textbf{116.4} & $\mathbf{108\%}$ \\
\midrule
\multicolumn{4}{l}{\emph{\textsc{hover}: error on the car's position}} \\
\quad trained without \textsc{hover}, 231M & 300.0 & 313.0 & $0\%$ \\
\addlinespace[2pt]
\quad trained with \textsc{hover}, 31M  & 258.1 & 303.2 & $7\%$ \\
\quad trained with \textsc{hover}, 93M  & 250.8 & 300.1 & $12\%$ \\
\quad trained with \textsc{hover}, 231M & 254.9 & 300.2 & $11\%$ \\
\quad trained with \textsc{hover}, 993M & 247.9 & 297.4 & $10\%$ \\
\addlinespace[2pt]
\quad \quad + self-forcing, 93M  & 131.6 & 167.2 & $61\%$ \\
\quad \quad + self-forcing, 231M & \textbf{118.3} & \textbf{152.7} & $\mathbf{83\%}$ \\
\bottomrule
\end{tabular}
\caption{%
\textbf{\pwm{} learns invented actions from pure synthetic data.} We compare \pwm{} trained  with and without novel actions. We evaluate how well the \textsc{magnet} and \textsc{hover} actions are modeled by measuring error on the ball and player position respectively. We first compare the rollouts over 2s
of play, in windows where the player uses the new action (1st column) and windows where they do not (2nd column). We then perform counterfactual evaluation by 
deleting the action from the prediction and measuring how much the error grows.
}
\label{tab:ability}
\end{table}

\subsection{Increasing frame rate}
\label{app:framerate}
Generating trajectories at any given frame rate with \rlsynth{} is trivial, unlike for videos: Downsampling actions and frame rate is possible but only at certain ratios, and upsampling requires dedicated processing. 
We train our \pwm{} at 10, 20, 40 and 60 fps using synthetically generated data from the SynthRoSc profile at different frame rates.
Note that a higher frame rate only improves interactivity if every generated state fits in the  state generation budget, i.e. 16.7 ms at 60 fps. One step of the transition model takes 8.5 ms with CUDA graphs (25 ms with \texttt{torch.compile} alone). The neural renderer adds 11.7\,ms per displayed frame, but only needs to run at the display rate (e.g.\ 20\,fps), not at the simulation / interaction rate. Therefore, with CUDA graphs, \pwm{} can execute at 60 fps for action input (the renderer staying at 20 fps display).
Finally, we verify that the synthetic higher fps data barely impacts performance of the trained models: \hCref{tab:fps-quality} compares \pwm{}s trained at 10 to 60 fps with the same 4s of context. The cost is a slightly larger state error over the first second and a gFID higher by 1--3 points. After the first second, state errors and pixel metrics stay close to those of the 10fps model. 

\begin{table}[tbh]
\centering
\footnotesize
\setlength{\tabcolsep}{3.5pt}
\resizebox{\linewidth}{!}{%
\begin{tabular}{l rrr rr rrr}
\toprule
& \multicolumn{3}{c}{State error $\downarrow$} & \multicolumn{2}{c}{At 30\,s} & \multicolumn{3}{c}{Video} \\
\cmidrule(lr){2-4}\cmidrule(lr){5-6}\cmidrule(lr){7-8}
Frame rate & 1\,s & 10\,s & 30\,s & Ego pos.\ (uu) $\downarrow$ & Flags $\uparrow$ & gFID $\downarrow$ & gPSNR $\uparrow$ & DINO drift $\downarrow$ \\
\midrule
10\,fps & \textbf{0.019}   & 0.198          & \textbf{0.236}  & \textbf{4046} & \textbf{0.878} & \textbf{11.2} & \textbf{16.42} & \textbf{0.230}  \\
20\,fps & 0.023$^*$         & \textbf{0.197} & 0.258$^*$       & 4670          & 0.860          & 12.7          & 16.41          & 0.231           \\
40\,fps & 0.023$^*$         & 0.206          & 0.249           & 4469          & 0.865          & 13.9          & 16.41          & 0.231          \\
60\,fps & 0.024$^*$         & 0.198          & 0.250           & 4530          & 0.877          & 13.1          & 16.41          & 0.232           \\
\bottomrule
\end{tabular}
}
\caption{%
Four \pwm{}s trained on the same \rlsynth{} gameplay at 10 to 60fps, all with 4s of context, so they see the same
hours of play. The videos are rendered by the same neural renderer. $^*$: paired difference to 10\,fps whose 95\% bootstrap confidence interval excludes 0, on 64 clips. 
}
\label{tab:fps-quality}
\end{table}

\subsection{Training \dswm{} with mixed supervision}
\label{app:mixed-supervision}
Paired (video, states) data exists only for the original Rocket Science dataset and is not easy to obtain as it requires access to the game engine and dedicated recording.
In contrast, state-only data can be generated synthetically and rapidly, for instance with \rlsynth{}.
The \dswm{} can train on paired, video-only and state-only clips by design, as its two streams are denoised separately.

In this experiment, we train on a mixture of data from two sources: The paired (video, states) Rocket Science dataset, and synthetic \rlsynth{} states only, where we only use trajectories where players can use the novel actions \textsc{magnet} or \textsc{hover} introduced in \hCref{app:novelbehavior}: That way, novel actions only exist in the state space. All sources are resampled to a unified 10 fps.
When a stream is missing in one sample, it is set as pure noise at input ($\tau=0$) and excluded from the loss. Since $\tau=0$ is also the ordinary fully-noised case, which does have a loss, a missing stream is marked by an explicit per-sample flag rather than read off $\tau$.
We train three \dswm{}s for 200k steps with the same compute: one on paired data only, a mixed model whose batches contain one third paired clips and two thirds state-only clips, and a control that sees only the mixed model's paired clips.

As shown in \hCref{tab:mixed-supervision}, the new actions are learned from states alone, matching our previous insights. After 200k steps, the mixed model responds to \textsc{magnet} and \textsc{hover} as causes, while the model trained on paired data only, which never saw these actions used, does not react at all. The mixed model also reproduces the engine's physics: \textsc{hover} holds the car at the same altitude as in the engine, and \textsc{magnet} pulls the ball towards the car, somewhat more slowly than the engine. This comes at a modest cost on the Rocket Science test set, and most of the gFVD cost comes from the mixed model seeing three times fewer paired clips, as the control trained on the same paired clips only shows. 
In conclusion, the synthetic state-only trajectories teach the \dswm{} new actions, at a modest cost on the original data.

\begin{table}[tbh]
\centering
\footnotesize
\setlength{\tabcolsep}{4pt}
\begin{tabular}{l cc rr rr rr}
\toprule
& \multicolumn{2}{c}{Batch share} & \multicolumn{2}{c}{\textsc{magnet}} & \multicolumn{2}{c}{\textsc{hover}} & \multicolumn{2}{c}{RoSc} \\
\cmidrule(lr){2-3}\cmidrule(lr){4-5}\cmidrule(lr){6-7}\cmidrule(lr){8-9}
Arm & paired & state & uu $\uparrow$ & $d$ $\uparrow$ & uu $\uparrow$ & $d$ $\uparrow$ & gFID $\downarrow$ & gFVD $\downarrow$ \\
\midrule
Paired only & 1   & --  & $-0.1$ & $-0.01$ & 0.4  & 0.08 & \textbf{10.62} $\pm$ 0.24 & \textbf{98.7} $\pm$ 2.4 \\
Paired only, 1/3 of the batch & 1/3 & -- & 0.0$^*$ & -- & 0.0$^*$ & -- & 10.80 $\pm$ 0.17 & 112.4 $\pm$ 2.0 \\
+ states    & 1/3 & 2/3 & \textbf{123.8} & \textbf{0.47} & \textbf{63.2} & \textbf{0.65} & 11.14 $\pm$ 0.04 & 119.0 $\pm$ 1.8 \\
\bottomrule
\end{tabular}
\caption{%
\textbf{Training the \dswm{} with paired and synthetic state-only data.} Batch share: paired RoSc clips (video and states) and \rlsynth{} state-only clips with the new \textsc{magnet} and \textsc{hover} actions. All arms train for 200k steps with the same compute, so ``+ states'' sees three times fewer paired clips. \textsc{magnet} / \textsc{hover}: how much the predicted position (ball for \textsc{magnet}, car for \textsc{hover}) changes when the new key is removed, and Cohen's $d$. A model that ignores the key scores 0. RoSc: protocol of \hCref{tab:mainresults}, mean $\pm$ std. The second row sees the same paired clips as ``+ states'' (a third of the batch, a three times smaller batch) and no state-only data. }
\label{tab:mixed-supervision}
\end{table}

\subsection{How much paired data does the \dswm{} need?}
\label{app:supervision-study}
We split the RoSc training set by match (the four views of a match stay on the same side) and train \dswm{}s for 100k steps in two setups (\hCref{tab:supervision-study}): \textbf{(B)} a share $X$ of the clips is paired and the rest keeps only its video. In \textbf{(A)}, no clip is paired, a share $X$ keeps only its states and the rest only its video. In setup (B), 10\% of pairs suffice for gFID and state error, and only gFVD keeps improving with more pairs. Without any pair, the video-only model trails a \vwm{} trained for the same 100k steps (12.58 vs.\ 10.45 gFID), whereas the fully paired model matches it within spread: the states are what makes the \dswm{} competitive on video. In setup (A), the two streams never see each other on the same clip and the joint model is unstable (16 to 84 gFID across $X$), and the state-only model has the best state error of all runs (2{,}052\,uu) but produces no usable video. Longer training does not fix setup (A): for $X$ between 0.3 and 0.9, gFID and gFVD are best after 30--60k steps and then degrade as the two streams drift apart.

\begin{table}[tbh]
\centering
\footnotesize
\setlength{\tabcolsep}{4pt}
\begin{tabular}{l rrrr}
\toprule
$X$ & gFID $\downarrow$ & gFVD $\downarrow$ & Pos.\ RMSE $\downarrow$ & Ball pos.\ err.\ $\downarrow$ \\
\midrule
\multicolumn{5}{l}{\emph{(B) $X$ paired + $(1-X)$ video-only}} \\
0 (video-only)   & 12.58 $\pm$ 0.17 & 135.9 $\pm$ 1.7 & -- & -- \\
0.1              & 11.16 $\pm$ 0.26 & 129.0 $\pm$ 2.4 & 2{,}156 $\pm$ 10 & 3{,}274 $\pm$ 43 \\
0.2              & 10.94 $\pm$ 0.16 & 131.1 $\pm$ 5.9 & 2{,}164 $\pm$ 29 & 3{,}280 $\pm$ 27 \\
0.3              & 11.37 $\pm$ 0.31 & 139.8 $\pm$ 5.2 & 2{,}166 $\pm$ 31 & 3{,}344 $\pm$ 52 \\
0.4              & 11.25 $\pm$ 0.33 & 133.3 $\pm$ 4.1 & 2{,}185 $\pm$ 46 & 3{,}392 $\pm$ 80 \\
0.5              & 11.02 $\pm$ 0.16 & 119.9 $\pm$ 3.0 & 2{,}178 $\pm$ 16 & 3{,}352 $\pm$ 65 \\
0.6              & 11.28 $\pm$ 0.18 & 127.4 $\pm$ 1.8 & 2{,}142 $\pm$ 11 & 3{,}295 $\pm$ 29 \\
0.7              & 11.33 $\pm$ 0.15 & 119.7 $\pm$ 3.5 & 2{,}175 $\pm$ 7  & 3{,}347 $\pm$ 13 \\
0.8              & 11.30 $\pm$ 0.12 & 115.5 $\pm$ 1.7 & 2{,}164 $\pm$ 18 & 3{,}362 $\pm$ 45 \\
0.9              & 11.04 $\pm$ 0.18 & 108.4 $\pm$ 1.0 & 2{,}177 $\pm$ 21 & 3{,}388 $\pm$ 53 \\
1 (all paired)   & 10.76 $\pm$ 0.08 & 108.1 $\pm$ 1.8 & 2{,}179 $\pm$ 47 & 3{,}381 $\pm$ 155 \\
\midrule
\multicolumn{5}{l}{\emph{Reference: \vwm{}, 100k steps (3 training runs)}} \\
\vwm{}           & 10.45 $\pm$ 0.27 & 106.7 $\pm$ 4.8 & -- & -- \\
\midrule
\multicolumn{5}{l}{\emph{(A) $X$ state-only + $(1-X)$ video-only, never paired}} \\
0.1              & 33.80 $\pm$ 0.61 & 415.9 $\pm$ 6.8   & 2{,}337 $\pm$ 14 & 3{,}399 $\pm$ 66 \\
0.2              & 16.12 $\pm$ 0.18 & 184.8 $\pm$ 9.4   & 2{,}257 $\pm$ 23 & 3{,}353 $\pm$ 80 \\
0.3              & 39.59 $\pm$ 0.53 & 455.5 $\pm$ 11.2  & 2{,}393 $\pm$ 29 & 3{,}956 $\pm$ 64 \\
0.4              & 43.54 $\pm$ 1.33 & 532.5 $\pm$ 22.9  & 2{,}442 $\pm$ 7  & 4{,}075 $\pm$ 37 \\
0.5              & 67.54 $\pm$ 1.91 & 809.5 $\pm$ 15.4  & 2{,}264 $\pm$ 18 & 3{,}677 $\pm$ 40 \\
0.6              & 32.89 $\pm$ 1.62 & 339.8 $\pm$ 13.0  & 2{,}373 $\pm$ 12 & 4{,}188 $\pm$ 21 \\
0.7              & 84.45 $\pm$ 2.87 & 972.3 $\pm$ 35.3  & 2{,}496 $\pm$ 23 & 4{,}284 $\pm$ 79 \\
0.8              & 25.60 $\pm$ 1.77 & 358.3 $\pm$ 27.9  & 2{,}597 $\pm$ 17 & 4{,}600 $\pm$ 42 \\
0.9              & 75.82 $\pm$ 1.10 & 1{,}132.9 $\pm$ 16.7 & 2{,}275 $\pm$ 30 & 3{,}591 $\pm$ 17 \\
1 (state-only)   & 465.30 $\pm$ 0.09 & 2{,}773.1 $\pm$ 1.7 & 2{,}052 $\pm$ 29 & 3{,}063 $\pm$ 84 \\
\bottomrule
\end{tabular}
\caption{%
\textbf{How much paired data does the \dswm{} need?} \dswm{}s trained for 100k steps on the RoSc training split, where only a share $X$ of the clips keeps both streams. (B): the other clips keep only their video. (A): no clip is paired, a share $X$ keeps only its states and the rest only its video. Evaluation as in \hCref{tab:mainresults}, mean $\pm$ std, one training run per $X$. Positions in uu. The fully paired row ($X=1$) is a \dswm{} trained for 100k steps with this study's recipe, hence its difference from the 250k-step model of \hCref{tab:mainresults}.}
\label{tab:supervision-study}
\end{table}

\section{Past noise level for \dswm{}}\label{app:past-noise}

\begin{figure}[tbh]
  \centering
  \includegraphics[width=\textwidth]{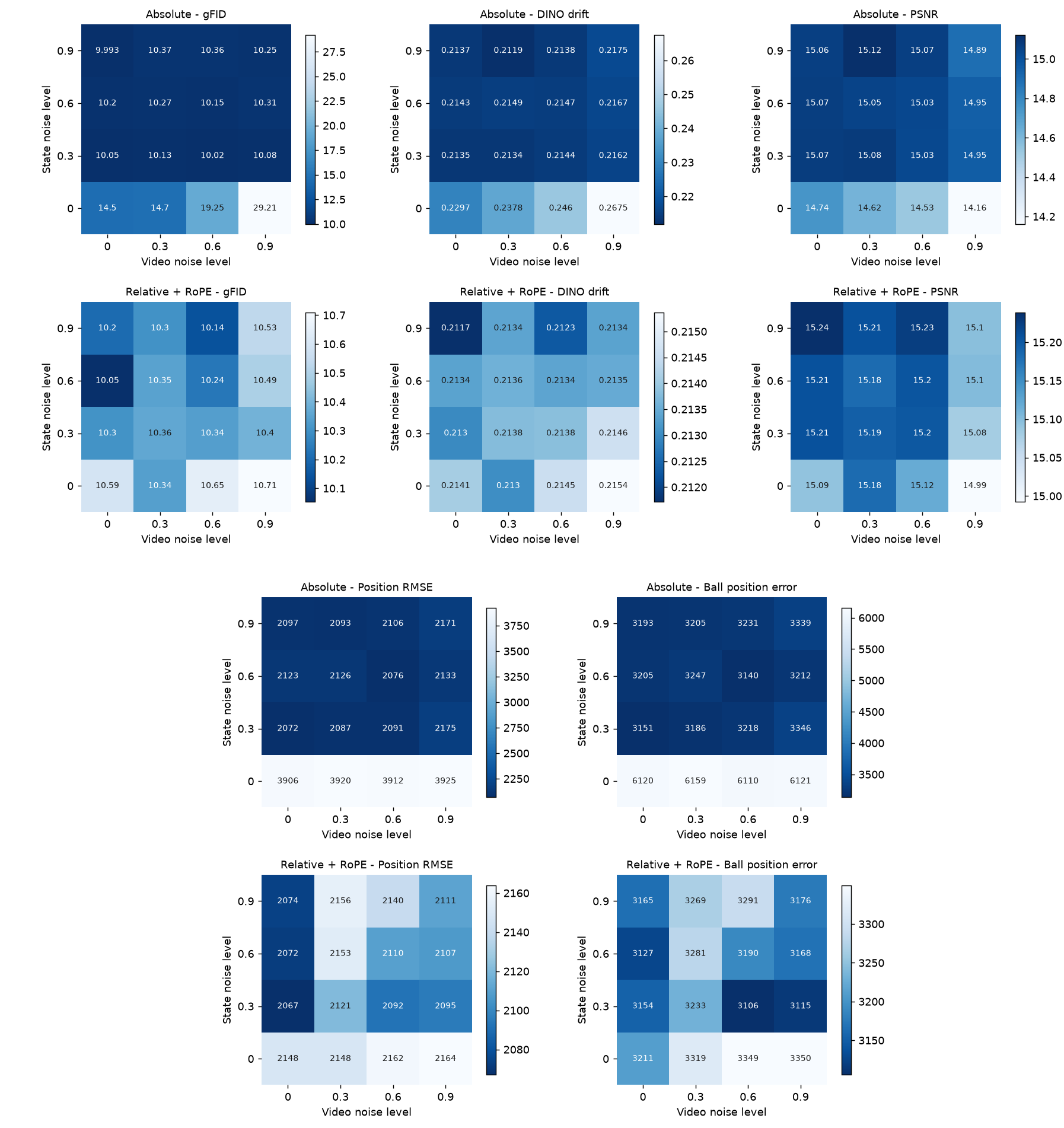}
  \caption{\label{fig:dswm-noise-sweep-1} 
  Preliminary sweep over past video and state noise levels in two \dswms{}, one with absolute (rows 1 and 3) and another with relative (rows 2 and 4) encoding of the state.
  Top: video metrics (gFID, DINO drift, PSNR). Bottom: state metrics (position RMSE, ball position error).}
\end{figure}

This section details how the video and state noise levels for the past timesteps were chosen for the \dswm{}. We write the noise level as $1-\tau$: a level of 0 means a clean past frame and 1 means pure noise. 
\hCref{fig:dswm-noise-sweep-1} shows a preliminary sweep on two models trained with 150k steps: one with absolute encoding of the states, another with relative encoding.

For both models, keeping the video noise level at 0 is optimal.
On the other hand, for the state noise, it is beneficial to increase it to a positive value.
The absolute-encoding model, in particular, obtains significantly better metrics when the past state is noised.
The relative-encoding model sees more modest improvements.

A second sweep at the end of training (250k steps), on five models, confirms that the exact level matters little once it is positive. We therefore set the past state noise level to 0.3 for the experiments in the main text.

\section{\dswm{} as an inverse renderer}
\label{app:state-estimation}

For this experiment, we use the \dswm{} with absolute state encoding and without an anchor.

Using the \dswm{} for state estimation is possible but complicated by the fact that the model is causal and not bidirectional.
The model therefore has no way to revise its prediction based on a future observation.

If we simply roll out a prediction of the model while teacher forcing the video stream, we run into issues: the model has to commit to one trajectory for each car.
If a hidden car then reappears on the screen in an unexpected position that the model did not predict, we find ourselves out of distribution, in a situation where the state is in disagreement with the video.

One possible solution is to set the past noise to 1 (pure noise, $\tau=0$), effectively predicting only based on the past video frames.
Since the predicted state is not kept in history, 
this resolves the error-correction issue.
However, we also lose temporal consistency, reducing the model's ability to track cars once they have left the screen.

In \hCref{fig:state-estimation} we opt for a middle-ground solution, in which we first denoise all 40 timesteps in the context window up to diffusion time $\tau=0.5$ (half-way between noise and data), using 5 diffusion steps.
Next, we individually finish the denoising of each frame, keeping its past frames at diffusion time 0.5.
Since the past frames are noisy, the model can decide not to trust them if they do not match the observation (i.e. a car appears on the screen in a different location than implied by the past state prediction), while still keeping some degree of temporal consistency.
This is related to the ``past noise'' stabilization technique described in \hCref{sec:dswm}.

\hCref{tab:state-estimation-rmse} uses a small experiment to compare this scheme (Halfway) with denoising only the current frame while the past states stay at full noise (Single-frame), and with denoising all 40 frames of the window jointly (Full history).

\begin{table}[tbh]
\centering
\small
\begin{tabular}{lr}
\toprule
Method & RMSE (uu) $\downarrow$ \\
\midrule
Single-frame & 1518 {\scriptsize [1252, 1802]} \\
Full history & 1506 {\scriptsize [1261, 1746]} \\
Halfway      & \textbf{1444} {\scriptsize [1185, 1708]} \\
\bottomrule
\end{tabular}
\caption{%
Position RMSE of the other cars' predicted positions when using the \dswm{} as a state estimator, for the three denoising schemes.
RMSE of the mean of 10 samples per frame, over 10 clips of 12\,s (120 frames). The brackets give a 95\% bootstrap interval over clips.
}
\label{tab:state-estimation-rmse}
\end{table}

\begin{table}[t]
\centering
\caption{The measurements used to detect policy bias. Each one reads the physical state of
the cars and the ball. The turn rate is the change of heading between two frames, in degrees
per frame at 20 frames per second. Frames are used only if the car moves faster than
50\,uu\,s$^{-1}$. Lengths are in Unreal units (uu). A car is about 120\,uu long.}
\label{tab:metric-definitions}
\begin{tabular}{p{0.21\linewidth}p{0.34\linewidth}p{0.37\linewidth}}
\toprule
measurement & what it means in plain words & how it is computed \\
\midrule
steering reversal rate &
how often the driver flicks the steering from one side to the other &
sign changes of the turn rate per second, median over (match, car) \\
turn-rate variability &
how much the steering varies from frame to frame &
standard deviation of the turn rate over moving frames \\
full-lock fraction &
how often the car turns as hard as it physically can &
share of turning frames above $0.85\times$ the car's turn limit \\
coasting fraction &
how often the driver uses neither throttle nor brake &
share of moving frames with both actions released \\
boost use, low tank &
willingness to spend boost when almost out &
mean of the boost action when the tank is below $25\%$ \\
boost use, full tank &
willingness to spend boost when full &
mean of the boost action when the tank is above $75\%$ \\
ball touches &
how much actually happens in the match &
ball speed changes above 500\,uu\,s$^{-1}$, per minute \\
speed, 90th percentile &
how fast the cars usually get &
90th percentile of car speed \\
idle fraction &
how often a car stands still &
share of frames below 50\,uu\,s$^{-1}$ \\
ball-chase fraction &
how often a car drives straight at the ball &
share of frames whose heading points at the ball \\
retreat fraction &
how often a car drives back toward its own goal &
share of frames whose heading points at own goal \\
floor coverage &
how much of the field the play uses &
entropy of the time spent per floor cell, $32\times40$ cells, normalized to 1 \\
between-car difference &
whether the four cars drive differently from each other &
relative spread of the four cars' turn-rate variability \\
between-policy difference &
whether two drivers choose differently in the same situation &
Jensen--Shannon divergence of the steering choice, conditioned on the ball's bearing and distance, in bits \\
kickoff rush rate &
whether all four cars attack at the kickoff &
share of kickoffs in which all four cars travel 400\,uu toward the center within 2\,s of the release \\
opening spread &
how varied the first three seconds after a kickoff are &
standard deviation of the car paths across kickoffs, grouped by start position, over the first 61 frames \\
demolitions &
how often a car destroys an opponent &
count per 5 minutes \\
\bottomrule
\end{tabular}
\end{table}

\section{Training agents inside state-centric world models}
\label{app:rl}
A cheap transition model can serve as an environment for reinforcement learning. We train a small policy with PPO entirely inside each transition model of the size ladder of \hCref{tab:pwmcost-current} and evaluate it zero-shot in RocketSim\footnote{\url{https://github.com/ZealanL/RocketSim}},  an independent open-source reimplementation of the game physics. 

\subsection{Setup}
\textbf{Task.} The policy controls the ego car and must reach the ball within $H=30$ frames at 10\,fps (3\,s), starting from a real moment of play. The reward is the per-frame progress towards the ball, plus a bonus at the first touch, which ends the episode. It depends on the state alone, so a state-centric world model provides it without a learned reward model. Policies train on 16{,}000 starts from the training split and are evaluated on 2{,}048 starts from the 60 held-out test matches. Each start comes with 39 real context frames that fill the world model's initial attention window.

\textbf{The world model as an environment.} Each transition model is used unchanged as a batched, steppable environment: given the ego action, the next frame is generated with the model's own 10-step sampler and appended to its key--value cache. Only the ego car's actions are given, as at serving time. The model imagines what the other three cars do. The policy observes 23 ego-centric features of the predicted state and picks one of 36 discrete key combinations (throttle, steer, boost, jump), held for one 100\,ms frame. PPO uses the same hyper-parameters and budget for every environment, with no per-model tuning.

\textbf{Evaluation.} Policies are run in RocketSim's flat arena (no goals, back walls or corner ramps), initialised from the episode's first state. The ego car follows the policy and the other three cars replay their recorded keys open loop. \emph{Success} is RocketSim's own car--ball contact event within 3\,s. Baselines are uniformly random actions, a scripted policy that drives at the ball, and PPO trained directly in RocketSim with the same number of steps, an upper reference with no transfer gap. GPU-hours are policy-training wall-clock (rollouts and PPO updates) on one H100.

\subsection{Results}
\label{app:rl-results}
\begin{figure}[tbh]
\centering
\includegraphics[width=0.95\linewidth]{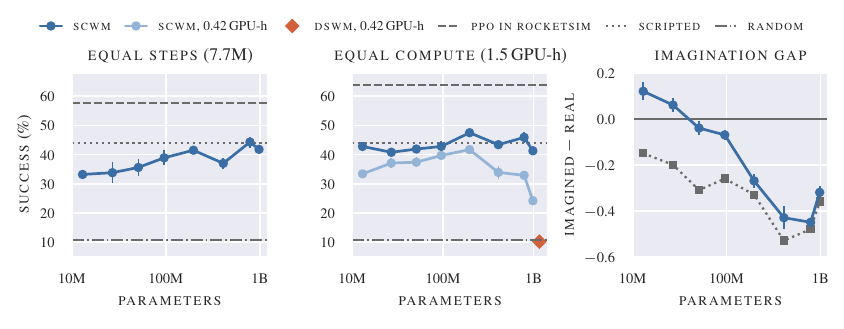}
\caption{\textbf{Training agents inside world models of different sizes.} A PPO policy is trained entirely inside each transition model and evaluated zero-shot in RocketSim on held-out starts (error bars: std). \textbf{(a)} RocketSim success after 7.7M imagined steps. \textbf{(b)} Success when every model gets the same policy-training compute: 1.5 GPU-hours (dark) or 0.42 GPU-hours (light). \textbf{(c)} Imagination gap (imagined minus RocketSim return) of the policies of (a) and of the fixed scripted policy (dotted): small world models are optimistic and predict successes that do not happen in the actual engine, while large ones are pessimistic. Reference lines are PPO trained in RocketSim (dashed, 7.7M steps in (a) and 77M in (b)), scripted policy (dotted) and random policy (dash-dotted).}
\label{fig:rl-imagination}
\end{figure}

\textbf{Equal number of steps.} Every transition model yields a policy that transfers to RocketSim, and success grows with model size up to about 200M parameters (\hCref{fig:rl-imagination}a). With the same number of imagined steps, success rises from 33\% at 13M to 41--44\% from 197M up, against 11\% for random actions and 44\% for the scripted policy. The training cost, however, grows with model size, from 0.16 GPU-hours at 13M to 1.5 at 983M.

\textbf{Equal compute (\hCref{tab:rl-compute}, \hCref{fig:rl-imagination}b).} With a fixed compute budget, small models catch up thanks to their speed, but a mid-sized model gives the best policy. In the same 1.5 GPU-hours, the 13M model takes 74M imagined steps against 7.5M for the 983M model, and the smaller models learn fastest early in training. By the end, the 13M model's policy overtakes the 983M model's (42.8\% vs.\ 41.3\% success), but the best policy comes from the 197M model of \hCref{tab:mainresults} (47.5\%, above the scripted policy's 44.0\%): more experience in the smallest model does not make up for a model of the right size. PPO trained in RocketSim reaches 64.0\%, the ceiling for this task and protocol.

\begin{table}[tbh]
\centering
\footnotesize
\resizebox{\linewidth}{!}{%
\begin{tabular}{l r r rr rr r}
\toprule
& & Imagined steps & \multicolumn{2}{c}{Success (\%)} & \multicolumn{2}{c}{Gap} & Imagined touch \\
\cmidrule(lr){4-5}\cmidrule(lr){6-7}
Environment & Params & in 1.5 GPU-h & @ 0.42 GPU-h & @ 1.5 GPU-h & @ 0.42 & @ 1.5 & @ 1.5 (\%) \\
\midrule
\pwm{} 256w & 13M & 73.8M & 33.4 $\pm$ 0.2 & 42.8 $\pm$ 0.9 & +0.12 $\pm$ 0.00 & +0.08 $\pm$ 0.02 & 48.5 $\pm$ 0.6 \\
\pwm{} 384w & 27M & 56.3M & 37.1 $\pm$ 1.6 & 40.8 $\pm$ 0.4 & $-0.01$ $\pm$ 0.02 & $-0.03$ $\pm$ 0.01 & 46.0 $\pm$ 0.6 \\
\pwm{} 512w & 51M & 48.6M & 37.4 $\pm$ 1.8 & 41.9 $\pm$ 1.4 & $-0.11$ $\pm$ 0.03 & $-0.08$ $\pm$ 0.04 & 44.6 $\pm$ 0.1 \\
\pwm{} 704w & 96M & 37.6M & 39.7 $\pm$ 0.1 & 42.8 $\pm$ 1.7 & $-0.15$ $\pm$ 0.01 & $-0.09$ $\pm$ 0.04 & 45.1 $\pm$ 0.5 \\
\pwm{} 1024w & 197M & 27.8M & 41.7 $\pm$ 0.5 & \textbf{47.5} $\pm$ 1.6 & $-0.28$ $\pm$ 0.02 & $-0.28$ $\pm$ 0.03 & 40.7 $\pm$ 0.4 \\
\pwm{} 1472w & 409M & 17.5M & 33.9 $\pm$ 2.3 & 43.4 $\pm$ 1.4 & $-0.42$ $\pm$ 0.03 & $-0.48$ $\pm$ 0.03 & 28.8 $\pm$ 0.5 \\
\pwm{} 2048w & 787M & 13.5M & 32.9 $\pm$ 0.9 & 45.9 $\pm$ 1.9 & $-0.36$ $\pm$ 0.02 & $-0.42$ $\pm$ 0.01 & 32.1 $\pm$ 0.7 \\
\pwm{} 2304w & 983M & 7.5M & 24.2 $\pm$ 1.3 & 41.3 $\pm$ 0.5 & $-0.18$ $\pm$ 0.08 & $-0.31$ $\pm$ 0.03 & 35.8 $\pm$ 0.9 \\
\midrule
PPO in RocketSim (CPU) & -- & 76.8M & -- & 64.0 $\pm$ 1.5 & -- & -- & -- \\
\bottomrule
\end{tabular}}
\caption{\textbf{Compute-matched comparison.} Every model trains for the same policy-training GPU-hours, so smaller models take more imagined steps. Gap: imagined return minus RocketSim return.}
\label{tab:rl-compute}
\end{table}

\textbf{Dual-stream world model.} The \dswm{} is too slow to serve as an environment. The size-matched \dswm{} of \hCref{tab:dswm-variants} can be wrapped in the same way, with the policy reading its state stream, but generating video makes it 57$\times$ slower than the 197M transition model. Given the 197M model's budget (0.42 GPU-hours), its policy stays at chance (10.2\% success). Even with 2.3M imagined steps (6.9 GPU-hours per run), it only reaches 19.2\%, below every transition model at the same number of steps, at 15--150$\times$ their cost.

\subsection{Where imagination-trained policies fail}
\label{app:rl-diagnosis}
\label{app:rl-harder}

\textbf{Small world models are too forgiving while large ones are pessimistic.} Policies trained in the 13M model imagine a higher return than they achieve in RocketSim, whereas from 51M up the imagined return falls below the real one (\hCref{fig:rl-imagination}c). The optimism does not come from the policy: even uniformly random keys reach the ball twice as often in the 13M model as in RocketSim (26\% vs.\ 12\% of episodes), while the largest models get this rate about right. Small models partly drive the ego car towards the ball whatever the keys say, a prior from the bot play in their training data.

\textbf{The main difference between model sizes is how they model contact with the ball.} When fed real RocketSim trajectories, the 13M model often misses the ball's response to a contact: in 29\% of real contacts its ball barely reacts, and the ball's velocity after a contact is off by 475\,uu/s (median), against 1{,}089 for an extrapolation that ignores the contact. From 197M up, the velocity error falls to 240--330\,uu/s and the ball fails to react less often, although no model gets contacts fully right.

\textbf{Harder policy objectives.} Precise shots remain out of reach at every model size. We test tasks that need accurate contact physics rather than reaching: \emph{Directional hit}: touch the ball and send it towards the opponent's end of the arena (above 1{,}000\,uu/s towards the target, 0.2\,s after contact). \emph{Power shot}: the same with a ball speed above 2{,}500\,uu/s. Every model gets 1.5 GPU-hours of policy training as before. Every policy trained in imagination reaches the ball about as often as the scripted policy, but few make a good contact: directional success is 12--16\% and power-shot success 8--9\% at every size, below the scripted policy (24\% and 22\%) and PPO trained in RocketSim (39\% and 23\%). In every model, the ball's response to a contact is the least reliable part of the imagined dynamics, which confirms contact dynamics as a core bottleneck for precise control.

\textbf{A second domain.} \hCref{app:vizdoom-rl} repeats these experiments on ViZDoom, with transition models from 13M to 796M parameters: From 52M up, policies trained in imagination come within about 2 points of PPO trained in the game at equal environment steps, so for combat the smallest working model gives the best policy under a fixed budget.

\section{A second domain: ViZDoom}
\label{app:vizdoom}
To test whether our findings carry over beyond Rocket League, we repeat the main comparison of \hCref{tab:mainresults} on another game. ViZDoom~\citep{kempka2016vizdoom} is a research platform built on the classic first-person shooter Doom: An agent sees the game through the player's eyes, while the engine exposes the underlying game state, such as the positions of players, items and projectiles, and the player's health and ammunition. Unlike Rocket League, where the camera follows a car around an open arena, the view moves through maze-like maps full of walls and corridors, thus a large chunk of the world is hidden at any time. We use deathmatches, in which the player fights bots, and Freedoom, the open-source replacement for Doom's graphics and levels.

\subsection{Setup}
\label{app:vizdoom-data}
\label{app:vizdoom-protocol}
We generate 1{,}026 hours of paired video and state with ViZDoom and the Freedoom assets: ten-minute deathmatches between the ego player and 4 to 8 built-in bots, on 14 Freedoom2 maps. The state holds the ego player's HUD values, 9 tracked players, 12 projectiles and the 8 nearest items, about 31 entity tokens per frame against 6 in Rocket League. All video models use the codec of Rocket League, with its projector and decoder fine-tuned on Doom frames ($288\times384$) for 30k steps. We train a 1.2B \vwm{}, a 1.19B \dswm{} and a \pwm{}, and evaluate them as in \hCref{tab:mainresults} on 240 test windows. The protocol differs from Rocket League in only a few points: The recordings run at 17.5\,fps but are read as 20\,fps, so the 4\,s context and 12\,s rollout cover 4.6\,s and 13.7\,s of play. The video models are trained for 100k steps at batch size 24 and the transition model is trained at batch size 96 with learning rate $8.7\times10^{-5}$. Finally, the renderer applies RoPE to the ego player only.

\subsection{Results}
\label{app:vizdoom-results}
\begin{table}[tbh]
\centering
\footnotesize
\setlength{\tabcolsep}{4pt}
\begin{tabular}{lcccccc}
\toprule
 & gFID $\downarrow$ & gFVD $\downarrow$ & gPSNR $\uparrow$ & \multicolumn{2}{c}{Position RMSE $\downarrow$} & GAN decoder \\
\cmidrule(lr){5-6}\cmidrule(lr){7-7}
 & & & & all & ego & gFID / gFVD \\
\midrule
Codec floor & 8.65 & 102.7 & 31.7 & -- & -- & 1.66 / 6.8 \\
Renderer on true states & 12.84 $\pm$ 0.05 & 132.0 $\pm$ 0.4 & 21.85 & -- & -- & 4.21 / 28.8 \\
\midrule
\vwm{} & 16.34 $\pm$ 0.33 & 158.8 $\pm$ 10.3 & 18.79 & -- & -- & 7.86 / 52.3 \\
\pwm{} & 15.60 $\pm$ 0.04 & 149.1 $\pm$ 3.8 & 18.50 & 351 $\pm$ 2 & 467 & 7.38 / 44.8 \\
\dswm{}, state re-noise 0 & 15.89 $\pm$ 0.18 & 160.1 $\pm$ 2.8 & 19.81 & 331 & 314 & -- \\
\dswm{}, state re-noise 0.3 & \textbf{14.95} $\pm$ 0.16 & 151.3 $\pm$ 2.6 & 19.97 & 304 & 310 & \textbf{6.58 / 43.2} \\
\bottomrule
\end{tabular}
\caption{\textbf{Main comparison on ViZDoom.} Position RMSE in map units, over all tracked entities and for the ego player. For the \pwm{}, they come from its transition model. Codec floor: test clips encoded and decoded by the codec alone, decoding each clip at once. State re-noise: noise level applied to the cached past states. The last column contains the same models decoded by the GAN-fine-tuned decoder as described in \hCref{sec:decoder} and \hCref{tab:decoder}.}
\label{tab:vizdoom-main}
\end{table}

\textbf{Findings.} Both state-centric models beat the \vwm{} on gFID in this second domain too (\hCref{tab:vizdoom-main}): 15.60 for the \pwm{} and 14.95 for the \dswm{}, against 16.34 for the \vwm{}. The \dswm{} also tracks the state best, mostly for the ego player (ego RMSE 310, against 467 for the \pwm{}'s transition model). As in Rocket League (\hCref{app:past-noise}), re-noising the cached past states at 0.3 beats no re-noising on every metric. The GAN-fine-tuned decoder of \hCref{sec:decoder} cuts gFID by more than half and gFVD by about two thirds for every model. The \dswm{} stays best on gFID and is now also best on gFVD, within noise of the \pwm{}.

\subsection{Training agents inside ViZDoom world models}
\label{app:vizdoom-rl}
We repeat the experiment of \hCref{app:rl} on ViZDoom: Policies are trained with PPO entirely inside \pwm{} transition models of five sizes and evaluated zero-shot in the game itself.

\textbf{Setup.} The environments are \pwm{} transition models trained with the recipe of \hCref{tab:mainresults} on the ViZDoom training split at five widths, from 13M to 796M parameters (50k steps, not converged). Starts are held-out moments of real play, with two tasks: \emph{pick-up} (navigation, 4\,s), collect the nearest available health or armour item, and \emph{frag} (combat, 5\,s), frag a visible enemy. We train PPO as in \hCref{app:rl}, for 1.5 GPU-hours per policy, and evaluate zero-shot in ViZDoom on 1{,}024 held-out starts per task. References are the same PPO trained in ViZDoom and a scripted policy that steers towards the target or the nearest visible enemy and fires when aimed.

\begin{table}[tbh]
\centering
\footnotesize
\setlength{\tabcolsep}{4pt}
\begin{tabular}{l r rr rr}
\toprule
& & \multicolumn{2}{c}{Navigation} & \multicolumn{2}{c}{Combat} \\
\cmidrule(lr){3-4}\cmidrule(lr){5-6}
Model & Steps in 1.5 GPU-h & 1.5 GPU-h & 4M steps & 1.5 GPU-h & 4M steps \\
\midrule
13M  & 34M / 41M & 4.6 $\pm$ 0.7 & 4.7 $\pm$ 0.7 & 4.1 $\pm$ 0.9 & 3.1 $\pm$ 0.6 \\
52M  & 25M & 26.9 $\pm$ 0.3 & 27.9 $\pm$ 0.1 & \textbf{27.1} $\pm$ 0.3 & 21.1 $\pm$ 1.1 \\
200M & 13M & 28.1 $\pm$ 0.3 & 28.8 $\pm$ 0.5 & 24.1 $\pm$ 1.0 & 19.7 $\pm$ 1.2 \\
414M & 8.1M & 28.4 $\pm$ 0.5 & 27.5 $\pm$ 0.7 & 23.4 $\pm$ 0.7 & 21.3 $\pm$ 0.2 \\
796M & 5.7M & 28.3 $\pm$ 0.4 & 28.2 $\pm$ 0.3 & 23.1 $\pm$ 1.3 & 20.7 $\pm$ 0.7 \\
\midrule
PPO in ViZDoom & -- & 30.1 $\pm$ 0.3$^*$ & 29.7 $\pm$ 0.6 & 23.9 $\pm$ 0.9$^*$ & 21.4 $\pm$ 1.0 \\
Scripted / random & & 27.4 / 5.1 & & 18.0 / 2.4 & \\
\bottomrule
\end{tabular}
\caption{\textbf{Agents trained in ViZDoom transition models: success in the game} (\%, mean $\pm$ std), after 1.5 GPU-hours of policy training and after 4M environment steps. Steps: imagined steps taken in 1.5 GPU-hours (navigation / combat where they differ). $^*$After 16M environment steps.}
\label{tab:vd-rl-main}
\end{table}

\textbf{Results.} There is a minimum model size, but no benefit from size beyond it (\hCref{tab:vd-rl-main}). Policies trained in the 13M model stay near the random level in the game, because its imagined ego hardly follows the keys. Every larger model yields policies that transfer. On navigation they reach the level of the scripted policy, about 2 points below PPO trained in ViZDoom, a gap that does not close with size. On combat they beat the scripted policy and match PPO trained in ViZDoom. Per environment step, every working size learns as fast as PPO in ViZDoom (4M-step columns), so under a fixed GPU budget the fastest model wins: the 52M model takes 25M steps in 1.5 GPU-hours against 5.7M for the 796M model, and gives the best combat policy (27.1\%).

\textbf{Where imagination-trained policies fail.} Every working model is pessimistic about success. The models move the ego roughly right, but almost never produce the rare, discrete HUD events (pick-ups and frags) that define success. They also enforce walls only softly: with the scripted policy steering towards the target, the imagined ego crosses a wall on a few percent of steps (more often at 13M), which never happens in real play. Neither error prevents transfer: the policy mostly has to steer and aim, which every working model gets right.

\end{document}